\documentclass[10pt,a4paper]{article}

\usepackage[a4paper,top=2.35cm,bottom=2.35cm,left=2.35cm,right=2.35cm,headheight=20pt]{geometry}
\usepackage[utf8]{inputenc}
\usepackage[T1]{fontenc}
\usepackage{mathpazo}
\usepackage[scaled=0.88]{inconsolata}
\usepackage{amsmath,amssymb}
\usepackage{booktabs}
\usepackage{tabularx}
\usepackage{multirow}
\usepackage{array}
\usepackage{graphicx}
\usepackage{algpseudocode}
\usepackage[dvipsnames]{xcolor}
\usepackage{xspace}
\usepackage{enumitem}
\usepackage{microtype}
\usepackage{fancyhdr}
\usepackage{titlesec}
\usepackage[font=small,labelfont=bf,labelsep=period]{caption}
\usepackage[numbers,sort&compress]{natbib}
\usepackage{placeins}
\usepackage{hyperref}

\definecolor{rkNavy}{HTML}{1B365D}
\definecolor{rkBlue}{HTML}{2B6CB0}
\definecolor{rkBg}{HTML}{F7FAFC}
\definecolor{rkRule}{HTML}{CBD5E0}
\definecolor{rkText}{HTML}{1A202C}
\definecolor{rednoteRed}{HTML}{FF2442}

\hypersetup{
  colorlinks=true,
  linkcolor=rkNavy,
  citecolor=rkBlue,
  urlcolor=rkBlue,
  pdftitle={RedKnot-MLA Technical Report: Cross-Prefix Deep-State Reuse for Multi-Agent Systems on DeepSeek-V4.1-Flash},
  pdfauthor={RedKnot Team}
}

\renewcommand{\headrulewidth}{0.4pt}
\renewcommand{\headrule}{\hbox to\headwidth{\color{rkRule}\leaders\hrule height \headrulewidth\hfill}}

\titleformat{\section}{\Large\bfseries\color{rkNavy}}{\thesection.}{0.6em}{}[\vspace{2pt}{\color{rkRule}\titlerule[0.5pt]}]
\titleformat{\subsection}{\large\bfseries\color{rkText}}{\thesubsection}{0.55em}{}
\titleformat{\subsubsection}{\normalsize\bfseries\color{rkNavy}}{\thesubsubsection}{0.5em}{}
\titlespacing*{\section}{0pt}{14pt plus 3pt minus 2pt}{7pt plus 2pt}
\titlespacing*{\subsection}{0pt}{10pt plus 2pt minus 2pt}{4pt plus 1pt}

\setlist[itemize]{leftmargin=1.4em,itemsep=2.5pt,topsep=3pt,parsep=0pt}
\setlist[enumerate]{leftmargin=1.6em,itemsep=2.5pt,topsep=3pt,parsep=0pt}

\newcommand{\sysname}{\textnormal{\textsc{RedKnot-MLA}}\xspace}
\newcommand{\us}{\_\allowbreak}
\newcommand{\code}[1]{\textnormal{\texttt{#1}}}

\newcounter{rkalg}
\newenvironment{rkalgorithm}[2][htbp]{%
  \begin{figure}[#1]%
  \refstepcounter{rkalg}%
  \small%
  \noindent\rule{\textwidth}{0.9pt}\par\vspace{2.5pt}%
  \noindent\textbf{\color{rkNavy}Algorithm~\therkalg}\hspace{0.55em}\textbf{#2}\par\vspace{2.5pt}%
  \noindent\rule{\textwidth}{0.45pt}\par\vspace{2pt}%
}{%
  \vspace{-2pt}\noindent\rule{\textwidth}{0.9pt}%
  \end{figure}%
}

\newcolumntype{L}[1]{>{\raggedright\arraybackslash}p{#1}}
\newcolumntype{C}[1]{>{\centering\arraybackslash}p{#1}}
\newcolumntype{R}[1]{>{\raggedleft\arraybackslash}p{#1}}
\newcolumntype{Y}{>{\raggedright\arraybackslash}X}

\begin{document}

\thispagestyle{empty}
\vspace*{-1.60cm}
\noindent\raisebox{-0.35\height}{\includegraphics[height=1.65cm]{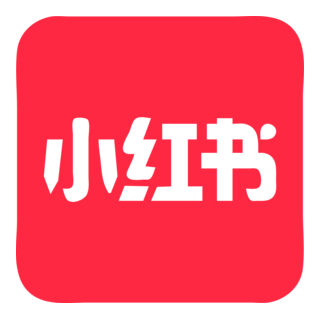}}\hspace{0.38cm}\scalebox{1.55}{\LARGE\bfseries\color{rkNavy}REDnote\hspace{0.20em}AI}\par
\vspace{6pt}
\noindent{\color{rkNavy}\rule{\textwidth}{1.4pt}}
\begin{center}
  \vspace{-2pt}
  {\LARGE\bfseries\color{rkNavy} \sysname: Cross-Prefix Deep-State Reuse for Multi-Agent Systems on DeepSeek-V4.1-Flash}\\[4pt]
  {\large\color{gray} Technical Report}\\[6pt]
   {\normalsize\bfseries RedKnot Team\textsuperscript{\normalfont\hyperref[sec:contributors]{$\dagger$}}}\\[3pt]
  {\small AI Infrastructure \& Distributed Systems Group, Xiaohongshu, Shanghai, China}\\[3pt]
  {\small\href{https://github.com/rednote-machine-learning/RedKnot}{\code{https://github.com/rednote-machine-learning/RedKnot}}}
  \vspace{-3pt}
\end{center}
\noindent{\color{rkRule}\rule{\textwidth}{0.6pt}}
\vspace{3pt}

{\footnotesize\linespread{1.05}\selectfont\noindent\fcolorbox{rkRule}{rkBg}{%
\begin{minipage}{\dimexpr\textwidth-2\fboxsep-2\fboxrule\relax}
\vspace{3pt}
\textbf{\color{rkNavy}Abstract.}\hspace{0.4em}%
Multi-agent LLM workflows---spanning autonomous software engineering (\code{OpenCode}, \code{Claude Code}, \code{Pi Agent}, \code{ChatDev}), repository localization (\code{RepoQA}), multi-hop reasoning (\code{AutoGen}, \code{Society-of-Mind}), deep web research (\code{GPT-Researcher}), and collaborative evaluation (\code{ChatEval}, \code{CAMEL})---execute as directed acyclic graphs (DAGs) of specialized subagents that repeatedly consume identical source files, tool outputs, and retrieved documents behind distinct role prompts. Conventional exact-prefix caching misses this cross-prefix sharing (44\%--69\% of uncached prefill tokens overall; 54\%--87\% along the DAG critical path), driving per-task inference costs on frontier commercial APIs to \$0.88--\$5.12 per coding task.\\
 We present \sysname, a non-invasive cross-prefix deep-state reuse runtime for \textbf{DeepSeek-V4.1-Flash} built atop \textbf{DeepInfer} and deployed on \textbf{8$\times$ Huawei Ascend~950DT} NPU clusters to achieve \textbf{ultra-low multi-agent inference cost} without sacrificing accuracy. \sysname physically decouples prefix-insensitive local sliding-window attention (SWA) KV states (shared read-only zero-copy) from prefix-sensitive global \code{C2}/\code{C1} compressed MLA states (selectively recovered via 128/128 boundary guards, Layer-2 JL-sketch top-6\% interior blocks, and parity-aware sparse CoW), compacting matched rows at Layer~3 and dispatching live rows through mask-free fused dual-bank sparse MLA kernels (\code{flash\us mla\us sparse\us fwd}).
Across six experimental suites on 8$\times$ Huawei Ascend~950DT, \sysname drives end-to-end SWE-Pro coding inference cost down to \textbf{\$0.025/task} on average (\textbf{\$0.019/task} on \code{OpenCode})---\textbf{3.2$\times$ cheaper} than standard \code{Prefix Caching} on the same 8$\times$ Ascend~950DT node and \textbf{35$\times$--205$\times$ cheaper} than mainstream commercial APIs---while preserving exact macro accuracy parity across eight multi-agent frameworks (\textbf{82.0\% vs.\ 82.0\%, 0.00\,pp net shift}, including 99.6\% on \code{OpenCode}, 99.4\% on \code{Pi Agent}, 95.0\% on \code{Claude Code}, 100\% on \code{RepoQA}, and 73.7\% on \code{Society-of-Mind}). It accelerates $B{=}1$ serving QPS by \textbf{1.99$\times$--4.12$\times$} across ten frameworks (mean \textbf{2.64$\times$}), lowers $B{=}32$ latency by \textbf{20.3\%--45.4\%} (mean \textbf{$-$31.8\%}), completes \textbf{+25.1\% to +72.0\%} more tasks in a 10-minute $B{=}16$ window (mean \textbf{+45.1\%}), cuts per-rank $B{=}16$ HBM by \textbf{60.5\%--64.0\%} (3.2$\times$ session capacity) and single-node KV transfer by \textbf{55.7\%--60.8\%}, and speeds up 64K host pinning by \textbf{128.4$\times$}.
\vspace{3pt}
\end{minipage}}}

\vspace{2pt}
\setcounter{tocdepth}{2}
\renewcommand{\contentsname}{\normalsize\color{rkNavy}Contents}
{\footnotesize\setlength{\parskip}{0pt}\linespread{0.88}\selectfont\tableofcontents}
\clearpage

\phantomsection
\section*{Introduction}
\addcontentsline{toc}{section}{Introduction}
\label{sec:intro}

Multi-agent LLM serving has evolved from isolated single-turn prompts to directed acyclic graphs (DAGs) of collaborating subagents~\cite{lin2024parrot,luo2026agentix,hong2024metagpt,anthropic2025multiagent,wu2024autogen}. Across autonomous software engineering (\code{OpenCode}~\cite{opencode2025}, \code{Claude Code}~\cite{anthropic2025multiagent}, \code{Pi Agent}~\cite{zechner2026pi}, \code{ChatDev}~\cite{qian2024chatdev}), repository code localization (\code{RepoQA}), multi-hop evidence synthesis (\code{AutoGen}~\cite{wu2024autogen}, \code{Society-of-Mind}), deep web research (\code{GPT-Researcher}~\cite{elovic2024gptresearcher}), and multi-referee collaboration (\code{ChatEval}~\cite{chan2024chateval}, \code{CAMEL}), specialized subagents repeatedly inspect identical shared artifacts---repository files, stack traces, retrieved web corpora, and peer critiques---behind distinct role instructions and conversation histories. Because identical token spans reappear behind divergent prompt prefixes and at shifted sequence offsets, conventional prefix-tree KV caching~\cite{zheng2024sglang,kwon2023vllm,agrawal2024sarathi} misses these segments and forces redundant prefill computation. Profiling representative multi-agent workflows on DeepSeek-V4.1-Flash reveals that non-prefix reusable context accounts for 44\%--69\% of uncached prefill tokens across an entire task, reaching 54\%--87\% along the DAG critical path that governs end-to-end job completion time~\cite{liu2026redknot}. At production scale, repeatedly recomputing these shared contexts makes autonomous multi-agent serving prohibitively expensive---often reaching \$0.88--\$5.12 per solved SWE-Pro coding task on commercial frontier APIs even with exact prompt caching enabled.

Existing position-independent caching (PIC) frameworks---including CacheBlend~\cite{yao2025cacheblend}, EPIC~\cite{hu2025epic}, ProphetKV~\cite{wang2026prophetkv}, KVCOMM~\cite{ye2025kvcomm}, CacheSlide~\cite{liu2026cacheslide}, and RelayCaching~\cite{geng2026relaycaching}---avoid full prefill by reusing cached KV states and recomputing a subset of tokens to restore cross-attention with the new prefix. However, mainstream PIC methods operate strictly at \emph{token granularity}, treating all KV states of a token as a monolithic, indivisible unit. This head-agnostic coupling introduces both algorithmic and systems bottlenecks. Algorithmically, attention heads exhibit sharply bimodal effective spans~\cite{xiao2025duoattention,tang2025razorattention,xiao2024streamingllm}: global states aggregate full-sequence dependencies and are highly sensitive to prefix changes, whereas local sliding-window states concentrate their attention mass within nearby tokens inside the shared segment itself. Under a fixed compute budget, token-level selection wastes most FLOPs recomputing prefix-insensitive local states while under-recovering prefix-sensitive global states. At the systems level, packing global and local states into monolithic pages triggers full-page copy-on-write (CoW) write amplification under concurrency, forces attention dispatch onto slow per-head masked kernels, and induces parallel execution skew and redundant single-node KV cache traffic.

Following the native hybrid KV cache architecture of DeepSeek-V4.1-Flash~\cite{deepseek2026v41flash}, we map sliding-window attention (SWA, $W{=}128$) rings to a \emph{local-head KV pool} and cross-layer shared compressed sparse MLA (\code{C2}/\code{C1}) latents to a \emph{global-head KV pool}. Building on this abstraction, we present \textbf{\sysname}, a non-invasive cross-prefix deep-state reuse runtime built atop DeepInfer~\cite{deepinfer2026} and deployed on \textbf{8$\times$ Huawei Ascend~950DT} NPU clusters. Its four core designs are:

\begin{itemize}
  \item \textbf{Decoupled global- and local-head KV reuse.}
  \sysname replaces monolithic token-level recomputation with asymmetric, pool-specific recovery policies. After executing the first three shallow layers (\code{L0}--\code{L2}) uncompacted under the target prefix to stabilize early hidden representations and sparse-indexer routing, \sysname concentrates selective cross-attention, symmetric 128-token head/tail boundary guards, 256-row interior divergence blocks (6\%), and \code{C2} pooling-parity recovery on prefix-sensitive global KV states while directly reusing interior local SWA KV states with lightweight pre-RoPE halo alignment.

  \item \textbf{Segregated dual-pool KV storage and mask-free dual-bank kernels.}
  \sysname physically separates local SWA states and global \code{C2}/\code{C1} states into independently managed 4{,}096-row coarse-page pools with chunk-scoped page pinning, dirty-gated cross-rank directory synchronization, and a zero-overhead native fast path for non-reuse batches. Concurrent subagents share read-only local pages zero-copy while isolating global updates via sparse page-level CoW and Layer-20 \code{C1} buffer aliasing. Retained query rows execute through Ascend~C mask-free fused dual-bank sparse MLA kernels (\code{flash\us mla\us sparse\us fwd}) under a single online softmax normalization.

  \item \textbf{Reuse-aware parallel execution and TP-Head separation.}
  Selective global recovery and Layer-3 row compaction introduce heterogeneous compute and memory-access demands across parallel ranks. \sysname combines CP8-sharded zero-All-Gather donor capture and \code{C2}-aligned ZigZag mirror compaction across context-parallel ranks with TP-Head channel separation and load balancing across tensor-parallel ranks, minimizing synchronization stalls and collective padding overhead.

  \item \textbf{Critical-path, benefit-aware KV transfer and tiered prefetching.}
  For single-node and disaggregated prefill--decode (PD) serving, \sysname schedules KV brick transfers using DAG critical-path priorities coupled with a closed-form overwrite threshold $\rho^*$, shipping only compact 128-token SWA window+sink halos and low-overwrite global bricks overlapped with prefix prefill while falling back to local rebuilds under contention. A content-addressed NVMe SSD $\leftrightarrow$ HBM cache tier further supports asynchronous lookahead prefetching across multi-agent steps.
\end{itemize}

\begin{figure}[htbp]
  \centering
  \includegraphics[width=\textwidth]{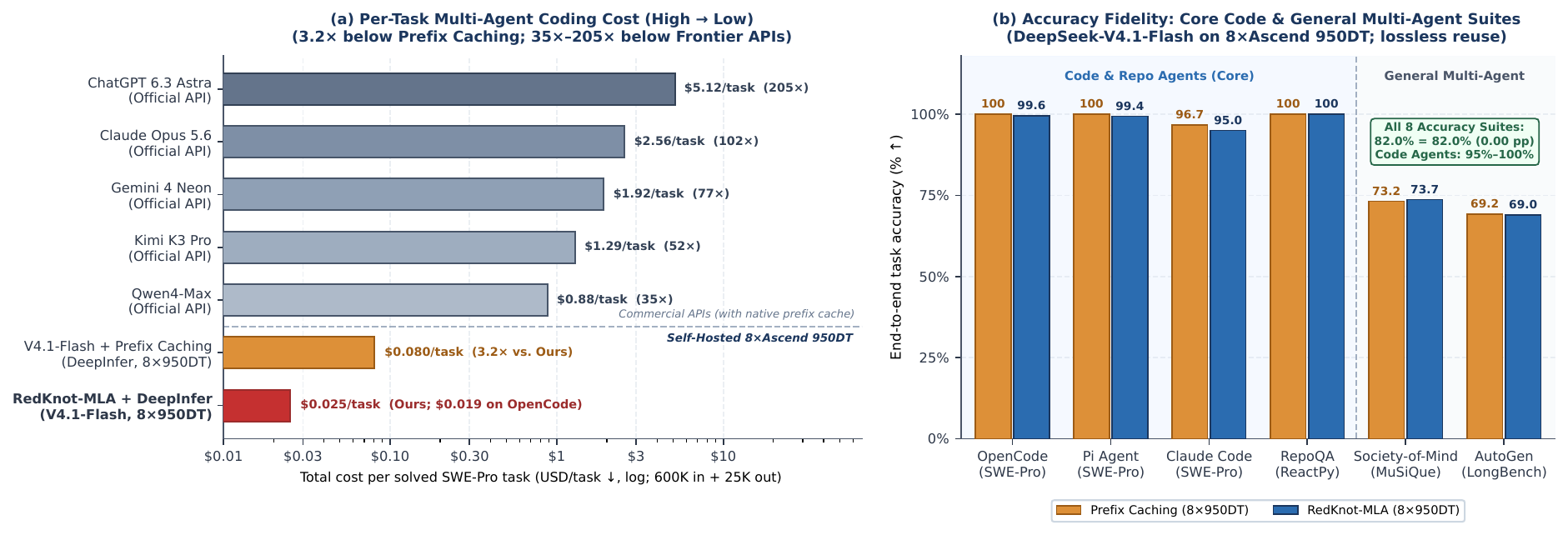}
  \caption{\textbf{Ultra-low per-task inference cost and lossless multi-agent accuracy of \sysname + DeepInfer + DeepSeek-V4.1-Flash on 8$\times$ Huawei Ascend~950DT.} (a)~Total inference cost \emph{per solved multi-agent SWE-Pro coding task} (sorted high-to-low; 600K input tokens with 15\% exact-prefix hit and 85\% cross-prefix miss + 25K output tokens per end-to-end task; frontier APIs---\code{ChatGPT 6.3 Astra}, \code{Claude Opus 5.6}, \code{Gemini 4 Neon}, \code{Kimi K3 Pro}, and \code{Qwen4-Max}---priced at late-2026 official rates including each provider's native exact-prefix cache discount on the 15\% prefix overlap; self-hosted 8$\times$ Ascend~950DT amortized baseline at \$0.080/task reduced by our measured 3.18$\times$ mean SWE-Pro coding-agent QPS speedup in Section~\ref{sec:exp:throughput} to \textbf{\$0.025/task}, and \textbf{\$0.019/task} on \code{OpenCode} at 4.12$\times$): \sysname is \textbf{3.2$\times$ cheaper} than \code{Prefix Caching} on the same 8$\times$ Ascend~950DT cluster and \textbf{35$\times$--205$\times$ cheaper} than frontier commercial APIs. (b)~End-to-end accuracy comparison across core code/repository agents (\code{OpenCode}, \code{Pi Agent}, \code{Claude Code}, \code{RepoQA}) and general multi-agent reasoning frameworks (\code{Society-of-Mind}, \code{AutoGen}) from Section~\ref{sec:exp:accuracy}, preserving \textbf{95.0\%--100\%} coding accuracy and exact \textbf{82.0\% = 82.0\% (0.00\,pp)} macro parity across all eight evaluated accuracy suites.}
  \label{fig:headline}
\end{figure}

We evaluate \sysname on \textbf{8$\times$ Huawei Ascend~950DT} across six comprehensive experimental suites covering multi-agent task accuracy, single-task ($B{=}1$) QPS speedup, concurrency latency scaling ($B \in \{1,2,4,8,16,32\}$), fixed-window completed task throughput ($B{=}16$), concurrent HBM scaling and single-node TP-Head KV transfer reduction, and key system parameter sensitivity with default calibration (Section~\ref{sec:experiments}). The defining production advantage of pairing \sysname + DeepInfer + DeepSeek-V4.1-Flash on 8$\times$ Huawei Ascend~950DT is \textbf{ultra-low multi-agent inference cost at lossless task accuracy}. As highlighted in Figure~\ref{fig:headline}, \sysname reduces SWE-Pro multi-agent coding cost to \textbf{\$0.025/task} on average (\textbf{\$0.019/task} on \code{OpenCode})---\textbf{3.2$\times$ cheaper} than exact \code{Prefix Caching} on the same 8$\times$ Ascend~950DT cluster and \textbf{35$\times$--205$\times$ cheaper} than mainstream commercial frontier APIs---while retaining \textbf{95.0\%--100\%} accuracy across core coding and repository agents (\code{OpenCode} 99.6\%, \code{Pi Agent} 99.4\%, \code{Claude Code} 95.0\%, \code{RepoQA} 100\%) and exact macro parity across all eight evaluated frameworks (82.0\% vs.\ 82.0\%, 0.00\,pp net shift). Across the full evaluation suite, \sysname improves $B{=}1$ QPS by \textbf{1.99$\times$--4.12$\times$} across ten frameworks (mean \textbf{2.64$\times$}), lowers $B{=}32$ latency by \textbf{20.3\%--45.4\%} (mean \textbf{$-$31.8\%}), completes \textbf{+25.1\% to +72.0\%} more tasks in a 10-minute $B{=}16$ window (mean \textbf{+45.1\%}), cuts $B{=}16$ per-rank KV HBM by \textbf{60.5\%--64.0\%} (3.2$\times$ session capacity) and single-node KV transfer by \textbf{55.7\%--60.8\%}, and accelerates 64K host pinning \textbf{128.4$\times$}.

\FloatBarrier

\begingroup
\providecommand{\archstep}[1]{%
  \textcircled{\raisebox{0.08ex}{\scriptsize\bfseries #1}}}

\section{Architecture Design}
\label{sec:arch}

\begin{figure}[htbp]
  \centering
  \includegraphics[width=\linewidth]{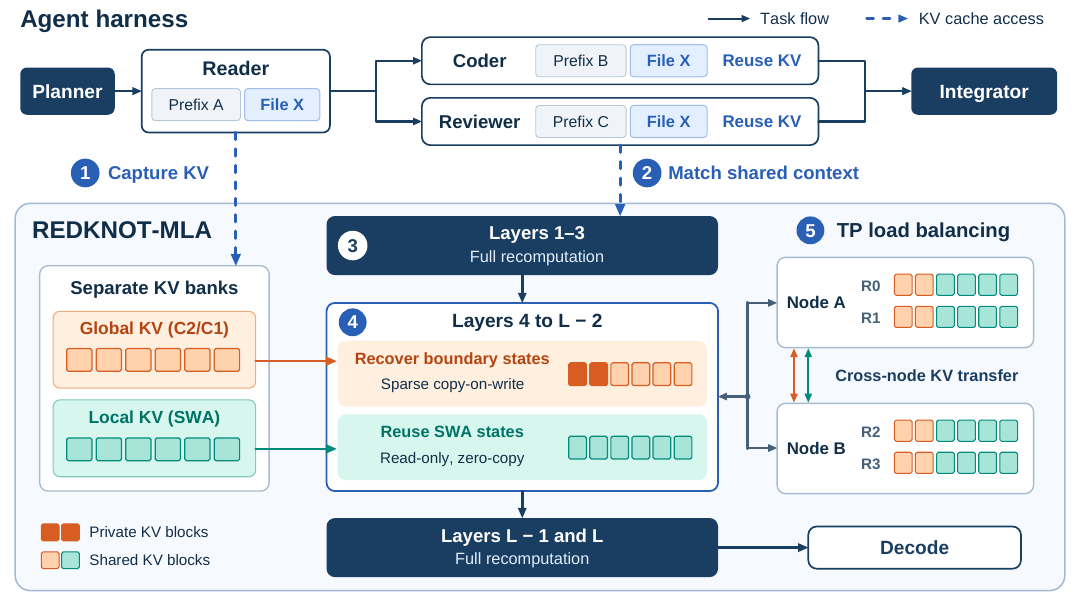}
  \caption{Architecture and execution workflow of \sysname. Solid arrows in the agent harness denote task dependencies; dashed arrows connect agent requests to KV capture and matching. Dark orange blocks represent request-private global updates, whereas outlined blocks represent shared pages. The diagram numbers the $L{=}40$ model layers from $1$ to $L$; implementation details in Sections~\ref{sec:arch:decoupling} and~\ref{sec:key_designs} use DeepInfer's zero-based layer IDs (\code{0}--\code{39}).}
  \label{fig:arch}
\end{figure}

\sysname is a non-invasive inference runtime built atop DeepInfer that enables collaborating subagents to reuse deep KV states across distinct prompt prefixes. In a multi-agent workflow, downstream subagents routinely read the same repository files, inspect the same tool outputs, or synthesize the same retrieved documents, yet each subagent prepends its own system role instructions and dialogue history before the shared material. Once these prefixes diverge, conventional radix- or block-prefix caching can no longer reuse the KV cache of the shared material even when its underlying token sequence is byte-for-byte identical. \sysname recovers this reuse opportunity online at inference time without altering model weights, agent scaffolding logic, or tool-invocation order.

The core architectural challenge is that matching an identical token span establishes \emph{what} text two requests share, but does not by itself establish \emph{which} cached states remain valid under a new prefix. In DeepSeek-V4.1-Flash, compressed global MLA KV states encode long-range dependencies across the entire preceding sequence, whereas sliding-window attention (SWA) KV states restrict each token's direct attention receptivity to a bounded 128-token local window. Consequently, changing a role prefix perturbs global and local KV states of the same shared span to vastly different degrees. \sysname exploits this asymmetry by matching maximal shared context spans and applying decoupled storage, recovery, and transfer policies to their global and local KV pools.

Figure~\ref{fig:arch} illustrates the end-to-end execution flow on a representative multi-agent coding DAG. A \emph{Planner} delegates repository inspection to a \emph{Reader} subagent, which processes shared file~\code{X} behind \code{Prefix A}. Downstream \emph{Coder} and \emph{Reviewer} subagents subsequently consume file~\code{X} behind \code{Prefix B} and \code{Prefix C}, respectively, before an \emph{Integrator} merges both branches. This fan-out/fan-in topology exposes two complementary reuse opportunities: the Reader can supply precomputed KV states of file~\code{X} to both downstream branches, and the concurrent Coder and Reviewer can share unmodified local and interior global pages zero-copy while isolating their distinct boundary updates. Each request proceeds through five coordinated steps:

\begin{itemize}
  \item \archstep{1}~\textbf{Capture KV cache.}
  During normal prefill of \code{Prefix A + File X}, inline donor hooks harvest local SWA states and global \code{C2}/\code{C1} states computed for file~\code{X} with zero extra forward passes, indexing the captured pages by deterministic content hashes and 32-token sequence anchors within the active task scope (\code{run\us id}).

  \item \archstep{2}~\textbf{Match shared context.}
  When the Coder or Reviewer submits a prompt, \sysname first resolves any exact prefix hit via zero-copy Fork-CoW and then scans the uncovered suffix to match file~\code{X} against registered donor spans. Because content hashes and token-tuple anchors are position-independent, \sysname locates file~\code{X}'s cached pages despite the new prefix and shifted starting offset; unmatched spans follow standard prefill.

  \item \archstep{3}~\textbf{Stabilize shallow and terminal boundaries.}
  To prevent early-layer prefix discrepancies from compounding across deep layers, \sysname executes the first three Transformer layers (1-based Layers~1--3; zero-based \code{L0}--\code{L2}) uncompacted across the full prompt under the target prefix. In DeepSeek-V4.1-Flash, running the third layer (\code{L2}) densely also allows the first \code{C2} producer and the sparse indexer to generate prefix-accurate latent keys and candidate indices for downstream layers. At the output boundary (depicted conceptually as terminal Layers~$L{-}1$ and $L$ in Figure~\ref{fig:arch}), \sysname preserves full representation fidelity for active suffix queries, trailing SWA rings, and speculative decoding slots.

  \item \archstep{4}~\textbf{Recover global KV states and reuse local KV states.}
  Across intermediate deep layers, \sysname physically compacts matched interior token rows at the entrance to Layer~4 (zero-based \code{L3}) and manages global and local KV banks independently. Prefix- and parity-affected global \code{C2}/\code{C1} entries are selectively reconstructed and written into request-private blocks via sparse page-level CoW, whereas interior local SWA pages remain read-only and shared zero-copy across concurrent subagents, requiring only trailing-window tail computation and lightweight pre-RoPE halo alignment. Fused dual-bank sparse MLA kernels attend jointly over both banks without explicit per-head masks.

  \item \archstep{5}~\textbf{Coordinate parallel execution and distributed KV routing.}
  To turn algorithmic row skipping into end-to-end wall-clock speedups across multi-device clusters, \sysname co-designs three systems mechanisms: (i) \emph{segregated dual-pool KV storage} to prevent small global CoW updates from duplicating 37 layers of local SWA state; (ii) \emph{reuse-aware parallel load balancing} across context-parallel (CP) and tensor-parallel (TP) ranks to eliminate synchronization bubbles after selective compaction; and (iii) \emph{critical-path, benefit-aware cross-node KV transfer}, which prioritizes missing blocks for DAG-critical subagents (e.g., prioritizing the Coder over a non-critical Reviewer branch) and skips network transfers whenever local rebuilding is cheaper.
\end{itemize}

\subsection{Decoupling Local-Head and Global-Head KV Caches}
\label{sec:arch:decoupling}

\sysname partitions the KV cache of DeepSeek-V4.1-Flash into two physically segregated storage pools: a read-only \emph{Local Pool} for per-layer SWA states and a sparse-CoW \emph{Global Pool} for cross-layer compressed \code{C2}/\code{C1} MLA states.

\textbf{Model layout and layer pipeline.}
DeepSeek-V4.1-Flash comprises $L{=}40$ Transformer layers (\code{L0}--\code{L39} in DeepInfer's zero-based indexing). Layers~\code{L0}--\code{L1} apply SWA alone, whereas Layers~\code{L2}--\code{L39} combine 128-token SWA ($W{=}128$) with compressed sparse multi-head latent attention (MLA) and routed Mixture-of-Experts (MoE) FFNs. Global MLA latents are produced at four source layers and shared across subsequent consumer bands: Layers~\code{L2}, \code{L8}, and \code{L14} produce \code{C2} latents via pairwise adjacent-token pooling (compression ratios $[2,2,2]$), while Layer~\code{L20} produces uncompressed 1:1 \code{C1} latents. Because \code{L0}--\code{L2} always run uncompacted in step~\archstep{3}, the \code{L2} \code{C2} bank is natively computed under the target prefix. Physical row compaction at the \code{L3} boundary governs the remaining 37 deep layers (\code{L3}--\code{L39}): in logical three-band mode (Figure~\ref{fig:arch}, and encoder-scoped direct mode where \code{L21}--\code{L39} run on compacted YoCo consumer rows), terminal layers preserve full consumer fidelity, while in online \code{pic\us compute\us mode=full} serving (Section~\ref{sec:key:compaction}), protecting the trailing 128-token window and sampler/DSpark (\code{NextN=5}) rows enables compacted execution cleanly through \code{L39}.

\textbf{Local-head KV cache and pre-RoPE halo alignment.}
For tokens inside shared file~\code{X}, only the initial $W{-}1$ positions have SWA windows that straddle the new role prefix; once the window lies strictly inside file~\code{X}, every directly attended token belongs to the shared span. \sysname keeps all interior SWA pages immutable inside the Local Pool so concurrent subagents on the same node reference the exact same physical memory zero-copy. To populate the target request's active decode SWA ring without mutating donor pages, \sysname retains and recomputes the trailing $W{=}128$ tokens of each matched span online. Because the earliest retained query after a skipped interior interval can attend up to $W{-}1{=}127$ preceding skipped positions, \sysname gathers at most 127 donor pre-RoPE rows as a \emph{halo}, applies target-position rotary embeddings (RoPE)~\cite{su2024roformer} and FP8 scale alignment on the fly, and feeds the resulting compact SWA bank into fused attention. Thus the 128-token tail populates the live decode ring, while the $\le 127$-row halo supplies exact local context at the compaction boundary.

\textbf{Global-head KV cache: cross-attention and pooling-parity recovery.}
Unlike bounded SWA rings, global \code{C2}/\code{C1} states aggregate full-sequence context and depend on token offsets through pairwise pooling. In Figure~\ref{fig:arch}, when the Coder reuses file~\code{X} behind \code{Prefix B} after the Reader processed it behind \code{Prefix A}, \sysname restores global fidelity through two mechanisms:
\begin{enumerate}
  \item \emph{Cross-attention recovery.} Cached global states from the Reader encode attention interactions with \code{Prefix A}. Scoping selective token-recovery policies---such as query-driven ProphetKV~\cite{wang2026prophetkv}, deviation-driven CacheBlend~\cite{yao2025cacheblend}, boundary-sink EPIC~\cite{hu2025epic}, or progressive two-stage (\code{L2}$\to$\code{L14}) suffix selection---exclusively to the Global Pool restores long-range dependencies with \code{Prefix B} while avoiding wasted FLOPs on prefix-invariant local SWA states.
  \item \emph{Pooling-alignment recovery.} At \code{C2} producer layers (\code{L8} and \code{L14}), pairwise token pooling introduces shift-parity sensitivity. Let $s$ and $t$ denote the starting token positions of file~\code{X} in the donor and target prompts, respectively. When $(t - s) \bmod 2 = 0$, interior token pairs remain phase-aligned with cached \code{C2} latents and are reused via vectorized slice copies, requiring recomputation only for boundary pairs that straddle the prefix or suffix edges. When $(t - s) \bmod 2 = 1$, an odd prefix-length shift displaces every pair by one token (e.g., shifting $(x_0,x_1),(x_2,x_3)$ to pair $x_0$ with the prefix tail and form $(x_1,x_2)$ inside file~\code{X}); \sysname reconstructs misaligned groups from cached pre-compression \code{global\us raw} donor states and re-applies \code{forward\us pre\us norm}. At \code{L20}, \code{C1} maintains a 1:1 token-to-latent mapping and requires no parity repair.
\end{enumerate}

\textbf{Sparse copy-on-write and \code{C1} buffer aliasing.}
Whenever global recovery updates boundary or parity-shifted entries of a shared segment, \sysname performs page-level CoW strictly within the Global Pool: the Coder and Reviewer allocate request-private global pages only for dirtied ranges while continuing to share unmodified interior global pages and 100\% of Local Pool SWA pages. In addition, at Layer~\code{L20} (\code{C1}), \sysname aliases \code{global\us prenorm} directly to \code{global\us raw}, eliminating redundant capture buffers and halving \code{L20} global HBM storage.

\subsection{KV Cache Management and Distributed Execution}
\label{sec:arch:locality}

\textbf{Coarse-grained spatial paging and task-scoped lifecycle.}
Multi-agent artifacts (source files, tool dumps, research reports) span long contiguous token intervals and exhibit bursty temporal reuse within a single workflow DAG. \sysname organizes deep-state pools into 4{,}096-row logical pages (a $32\times$ reduction in page metadata over 128-row paging) and applies chunk-scoped pinning (\code{pin\us for\us materials}) so each prefill step locks only the donor pages intersected by the current chunk. Under context parallelism (\code{CP8}), donor capture is strictly rank-local: each rank stores its own contiguous $1/8$ shard with zero All-Gather collectives. Every cached bundle and anchor is tagged with the workflow's \code{run\us id}; upon task completion, a single collective \code{evict\us run(run\us id)} reclaims all task-scoped pages across all 8 ranks, backed by idle-TTL expiration and reference-counted LRU eviction to guarantee zero HBM leakage.

\textbf{Reuse-aware parallel load balancing.}
Selective state reuse introduces two forms of multi-device skew that \sysname resolves across parallel dimensions. Under tensor parallelism (TP) on models with heterogeneous per-head spans, static head sharding can assign disproportionately more prefix-sensitive global heads to specific ranks, leaving peer ranks stalled at \code{AllReduce} barriers; permuting KV-head channels at model load time distributes global and local heads evenly across TP ranks with zero runtime overhead (while in DeepSeek-V4.1-Flash, shared MLA latents naturally balance per-query head work across TP ranks). Under context parallelism (CP) in DeepInfer, variable-length row dropping at Layer~3 can unbalance active query tokens and causal attention work across sequence shards; \sysname repacks surviving rows into a \code{C2}-aligned ZigZag mirror layout across CP ranks (Section~\ref{sec:key:compaction}), balancing dense projection, MoE, and causal attention workloads.

\textbf{Critical-path, benefit-aware cross-node KV transfer.}
In distributed or prefill--decode (PD) disaggregated deployments, subagents consuming shared context~\code{X} may run on different nodes, contending for finite interconnect bandwidth $\mathrm{BW}$. Let $S_b$ denote the byte size of a KV brick $b$, $T_{\mathrm{xfer}}(b) = S_b / \mathrm{BW}$ its network transfer time, $T_{\mathrm{rebuild}}(b)$ its local recomputation time, and $\rho_b \in [0,1]$ the fraction of $b$'s entries that will be overwritten during destination recovery. Because only $(1-\rho_b)$ of transferred bytes yield net reuse, transferring $b$ outperforms local rebuilding iff $\rho_b < \rho^*$, where
\begin{equation}
  \mathrm{Benefit}(b) = \frac{(1-\rho_b)\,T_{\mathrm{rebuild}}(b)}{T_{\mathrm{xfer}}(b)} - 1 > 0
  \quad\Longleftrightarrow\quad
  \rho_b < \rho^* = 1 - \frac{S_b}{\mathrm{BW}\cdot T_{\mathrm{rebuild}}(b)}.
  \label{eq:arch_rho_star}
\end{equation}
Read-only local SWA bricks have $\rho_b = 0$ and always maximize transfer utility, whereas heavily overwritten global bricks ($\rho_b \ge \rho^*$) bypass the network for local rebuild. \sysname couples Eq.~\eqref{eq:arch_rho_star} with DAG critical-path metadata from the agent harness to schedule eligible transfers across four strict priority tiers---$\code{P1}\text{ (critical, local)} \succ \code{P2}\text{ (critical, global, }\rho_b < \rho^*\text{)} \succ \code{P3}\text{ (non-critical, local)} \succ \code{P4}\text{ (non-critical, global, }\rho_b < \rho^*\text{)}$---overlapped with local target-prefix prefill. In Figure~\ref{fig:arch}, if the Coder lies on the critical path, its missing bricks preempt those needed solely by the Reviewer, and any transfer missing its layer execution deadline falls back to local computation to bound tail TTFT.
\par
\endgroup

\definecolor{rkA}{HTML}{205C9C}
\definecolor{rkB}{HTML}{076A64}
\definecolor{rkAPale}{HTML}{EAF2FC}
\definecolor{rkBPale}{HTML}{E5F4F0}
\definecolor{rkGray}{HTML}{485C71}
\definecolor{rkMute}{HTML}{F0F3F7}
\newcommand{\rkBlock}[5]{\put(#1,#2){\color{#5}\rule{#3\unitlength}{#4\unitlength}}}
\newcommand{\rkMid}[4]{\put(#1,#2){\makebox(0,0){\color{#3}#4}}}
\newcommand{\rkDown}[4]{\put(#1,#2){\makebox(0,0)[t]{\color{#4}\resizebox*{!}{#3\unitlength}{$\downarrow$}}}}
\newcommand{\rkCell}[5]{\rkBlock{#1}{#2}{24}{17}{#3}\put(#1,#2){\makebox(24,17){\color{#4}\bfseries #5}}}
\newcommand{\rkWorkflow}{%
\begingroup
\setlength{\unitlength}{1pt}\rmfamily\fontsize{9}{10.5}\selectfont
\resizebox{\linewidth}{!}{%
\begin{picture}(460,161)
\linethickness{0.8pt}
\rkBlock{0}{136}{460}{25}{rkNavy}
\rkMid{230}{148.5}{white}{\bfseries Annotated request\quad\textnormal{\color{white}\texttt{messages[]}\quad+\quad\texttt{X-RedKnot-Run-Id}\quad+\quad\texttt{X-RedKnot-Hack-Ids}}}
\rkDown{112}{136}{12}{rkA}
\rkDown{348}{136}{12}{rkB}
\rkBlock{0}{0}{224}{122}{rkAPale}
\rkBlock{236}{0}{224}{122}{rkBPale}
\rkBlock{0}{100}{224}{22}{rkA}
\rkBlock{236}{100}{224}{22}{rkB}
\rkMid{112}{111}{white}{\bfseries A\quad Artifact IDs and SSD prefetch}
\rkMid{348}{111}{white}{\bfseries B\quad Prompt tokens and execution}
\rkMid{112}{89}{rkNavy}{\bfseries Look up the artifact key}
\rkMid{348}{89}{rkNavy}{\bfseries Match the uncovered suffix}
\rkMid{112}{77}{rkGray}{\texttt{prefetch\us batch} $\to$ \texttt{prefetch\us to\us hbm}}
\rkMid{348}{77}{rkGray}{\texttt{prefix.begin} $\to$ \texttt{plan\us spans}}
\rkDown{112}{70}{10}{rkA}
\rkDown{348}{70}{10}{rkB}
\rkMid{112}{51}{rkNavy}{\bfseries Check memory, pending reads and SSD}
\rkMid{348}{51}{rkNavy}{\bfseries Score L2 divergence and vote on rows}
\rkMid{112}{39}{rkGray}{New reads run in the cache thread pool}
\rkMid{348}{39}{rkGray}{Ranks compare votes and plan digests}
\rkDown{112}{32}{9}{rkA}
\rkDown{348}{32}{9}{rkB}
\rkBlock{5}{4}{214}{17}{white}
\rkBlock{241}{4}{214}{17}{white}
\rkMid{112}{12.5}{rkA}{\bfseries Ticket\quad\texttt{hbm\us hit}\, / \,\texttt{prefetching}\, / \,\texttt{ssd\us miss}}
\rkMid{348}{12.5}{rkB}{\bfseries Layer 3\quad Compact or keep all rows}
\end{picture}}%
\endgroup}
\newcommand{\rkBanksDual}{%
\begingroup
\setlength{\unitlength}{1pt}\rmfamily\fontsize{9}{10.5}\selectfont
\resizebox{\linewidth}{!}{%
\begin{picture}(460,174)
\linethickness{0.8pt}
\rkBlock{0}{147}{460}{27}{rkMute}
\rkMid{62}{160.5}{rkNavy}{\bfseries Live query $q$}
\rkMid{166}{160.5}{rkA}{\bfseries Local SWA\quad $[1,3]$}
\rkMid{286}{160.5}{rkB}{\bfseries Global top-512\quad $[0,2,-1]$}
\rkMid{402}{160.5}{rkGray}{$-1$ masked}
\rkDown{112}{147}{11}{rkGray}
\rkDown{348}{147}{11}{rkGray}
\rkBlock{0}{38}{224}{96}{rkBg}
\rkBlock{236}{38}{224}{96}{rkBg}
\rkBlock{0}{113}{224}{21}{rkNavy}
\rkBlock{236}{113}{224}{21}{rkNavy}
\rkMid{112}{123.5}{white}{\bfseries Ascend 950DT (CANN 9.3)\quad Single base}
\rkMid{348}{123.5}{white}{\bfseries NVIDIA H200 (SM90)\quad Dual pointers}
\rkMid{112}{101}{rkGray}{Global indices shift by $+n_S{=}4$}
\rkMid{348}{101}{rkGray}{Zero-concat; bank-relative indices}
\rkCell{25}{77}{rkAPale}{rkA}{$S_0$}
\rkCell{50}{77}{rkA}{white}{$S_1$}
\rkCell{75}{77}{rkAPale}{rkA}{$S_2$}
\rkCell{100}{77}{rkA}{white}{$S_3$}
\rkCell{125}{77}{rkB}{white}{$G_0$}
\rkCell{150}{77}{rkBPale}{rkB}{$G_1$}
\rkCell{175}{77}{rkB}{white}{$G_2$}
\rkMid{37}{68}{rkGray}{0}
\rkMid{62}{68}{rkA}{\bfseries 1}
\rkMid{87}{68}{rkGray}{2}
\rkMid{112}{68}{rkA}{\bfseries 3}
\rkMid{137}{68}{rkB}{\bfseries 4}
\rkMid{162}{68}{rkGray}{5}
\rkMid{187}{68}{rkB}{\bfseries 6}
\rkCell{254}{77}{rkAPale}{rkA}{$S_0$}
\rkCell{279}{77}{rkA}{white}{$S_1$}
\rkCell{304}{77}{rkAPale}{rkA}{$S_2$}
\rkCell{329}{77}{rkA}{white}{$S_3$}
\rkCell{368}{77}{rkB}{white}{$G_0$}
\rkCell{393}{77}{rkBPale}{rkB}{$G_1$}
\rkCell{418}{77}{rkB}{white}{$G_2$}
\rkMid{266}{68}{rkGray}{0}
\rkMid{291}{68}{rkA}{\bfseries 1}
\rkMid{316}{68}{rkGray}{2}
\rkMid{341}{68}{rkA}{\bfseries 3}
\rkMid{380}{68}{rkB}{\bfseries 0}
\rkMid{405}{68}{rkGray}{1}
\rkMid{430}{68}{rkB}{\bfseries 2}
\rkMid{112}{49}{rkNavy}{\texttt{flash\us mla\us sparse\us fwd}\quad $[1,3,4,6,-1]$}
\rkMid{348}{49}{rkNavy}{\texttt{\us dual\us bank\us sparse\us attn\us dyn}\quad $16{\times}32$}
\rkDown{112}{38}{12}{rkGray}
\rkDown{348}{38}{12}{rkGray}
\rkBlock{0}{0}{460}{24}{rkMute}
\rkMid{230}{12}{rkNavy}{\bfseries Active slots\quad \textcolor{rkA}{$S_1, S_3$}\quad $\cup$\quad \textcolor{rkB}{$G_0, G_2$}\qquad One joint online softmax over SWA, Global top-512, and sink $s$}
\end{picture}}%
\endgroup}

\section{RedKnot-MLA Implementation}
\label{sec:key_designs}

When a downstream subagent (such as an \code{OpenCode} verifier) inspects a repository file that an upstream builder has already processed, its distinct system prompt breaks exact prefix reuse even though the file's token sequence is unchanged. The agent harness or ingress proxy can identify the recurring artifact early, while the DeepInfer worker must validate resident pages, score shallow-layer prefix divergence, decide which token rows can safely skip deep-layer computation, and orchestrate decoupled local and global KV reuse across Layers~\code{L3}--\code{L39}. We trace this end-to-end execution path through the unified \sysname runtime integrated with DeepInfer for DeepSeek-V4.1-Flash, together with dual hardware operator stacks targeting Huawei Ascend~950DT (CANN~9.3.0.P256) and NVIDIA H200 (Hopper SM90).

\subsection{Agent Harness, Artifact Indexing, and SSD Prefetch}
\label{sec:key:harness}
\label{sec:key:routing}

\textbf{Explicit workflow hooks.}
In \code{agent\us harness/base.py}, \code{BaseAgentAdapter.run\us workflow} consumes declarative \code{AgentStepSpec} descriptors emitted by the \code{OpenCode}, \code{ChatEval}, and \code{GPT-Researcher} adapters. In \code{opencode\us adapter.py}, for instance, an explorer publishes file~$A$ (\code{redknot\us attention.py}) in \code{publish\us artifacts}; the builder reuses~$A$, publishes file~$B$ (\code{ssd\us kv\us cache.py}), and declares lookahead hints indicating that the downstream verifier will require both artifacts. At workflow step~$t$, let $R_t$ denote the artifact IDs in \code{reuse\us artifacts} and $L_t$ those in \code{prefetch\us next\us artifacts}. The adapter dispatches
\begin{equation}
  F_t=\operatorname{unique}(R_t\mathbin{\Vert}L_t)
  \quad\text{to the prefetch endpoint}, \qquad R_t\quad\text{in the chat request headers},
  \label{eq:rklookahead}
\end{equation}
where $\Vert$ denotes list concatenation and deduplication preserves first-occurrence order. For the builder step, $R_t=[A]$ and $L_t=[A,B]$, yielding $F_t=[A,B]$. Because the builder has not yet published~$B$ when its step begins, the speculative prefetch of~$B$ safely returns a miss and is re-requested when the verifier executes.

\begin{figure}[!htb]
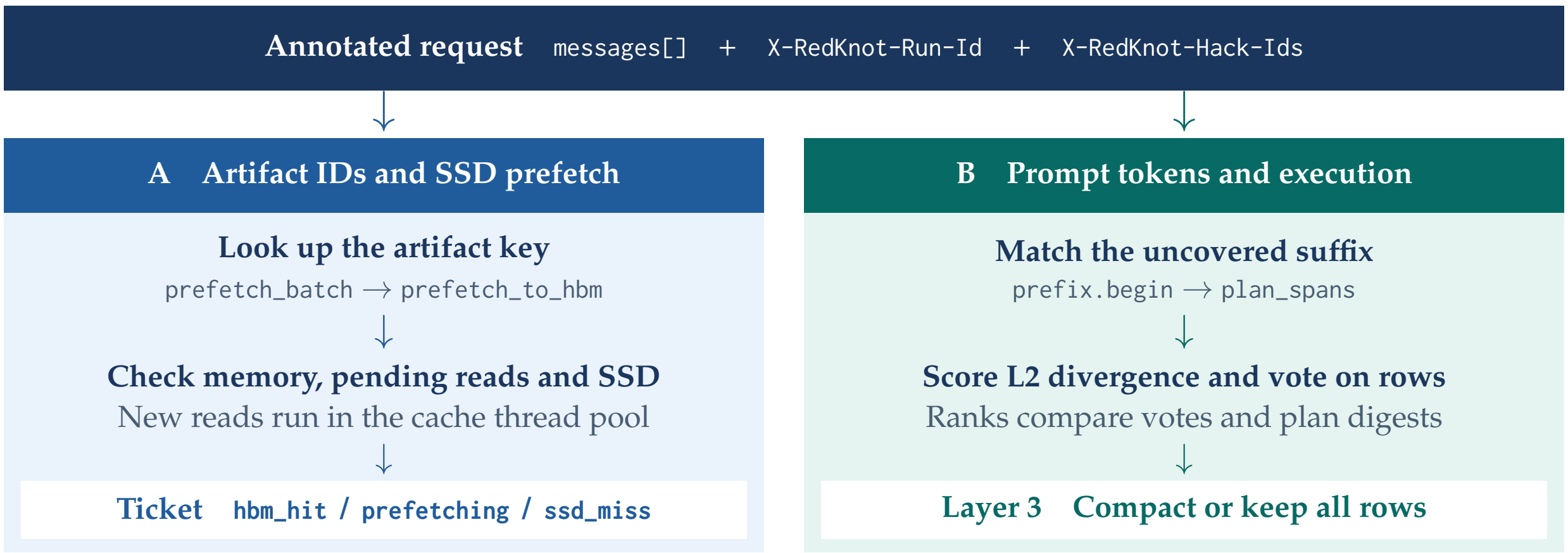

\centering
\rkWorkflow
\caption{\textbf{Two coordinated decisions on an annotated request.} Branch~A resolves content-addressed artifact IDs and schedules asynchronous SSD-to-memory prefetch tickets. Branch~B matches exact token anchors in the uncovered suffix against validated worker HBM pages, scores L2-boundary divergence, and requires collective worker agreement before authorizing Layer-3 row compaction.}
\label{fig:rkpaths}
\end{figure}

\textbf{Transparent proxy hook for unmodified clients.}
For unmodified third-party CLIs and SDKs (including Anthropic \code{/v1/messages} clients such as \code{Claude Code} and OpenAI clients such as \code{Pi Agent}), \code{HackIDPrefetchProxy.start} interposes a lightweight loopback HTTP handler. Its chunker \code{extract\us hack\us ids} splits message bodies on blank lines and hashes blocks of at least 512 characters by default (falling back to the full message body if no sub-block qualifies). Under an internal lock, the proxy tracks previously observed chunks in \code{\us seen\us hack\us ids}, posts recurring IDs to \code{/v1/redknot/hack/prefetch}, awaits the non-blocking submission ticket, and forwards the annotated chat completion request (Figure~\ref{fig:rkpaths}).

\textbf{Content-addressed artifact identity.}
In \code{redknot\us backend/hack\us id\us registry.py}, \code{make\us hack\us id} computes a SHA-256 digest over a schema version tag, model checkpoint ID, task namespace (\code{run\us id}), artifact kind, and raw text content. Each key is formatted as \code{hk\us <kind4>\us <sha256[:24]>}. Because explicit workflow adapters tag the semantic artifact kind whereas the transparent proxy tags the client framework name, their namespaces remain cleanly isolated. \code{HackIDRegistry} tracks storage paths, token counts, and residency states in \code{\us entries[hid]} while grouping task-scoped keys under \code{\us by\us run[run\us id]} for bulk reclamation.

\textbf{Atomic SSD persistence and byte-budgeted hot cache.}
\code{RedKnotBackend.store\us hack\us kv} delegates persistence to \code{SSDHBMKVCacheManager.store} in \code{ssd\us kv\us cache.py}. The helper \code{\us save\us tensor\us dict\us atomic} materializes contiguous host tensors, writes a temporary \code{.safetensors} archive (with a PyTorch serialization fallback) sharded under \code{blobs/<id[:6]>/}, and atomically renames both the blob file and \code{hack\us id\us index.json}. Above SSD storage, an \code{OrderedDict} hot cache enforces a capacity budget~$B$ in bytes. Letting $U$ denote resident bytes after removing any stale version of key~$h$ and $\mathcal{T}_h$ denote the tensor set of~$h$, admission evicts the shortest LRU prefix~$E$ satisfying
\begin{equation}
 b(h)=\sum_{T\in\mathcal T_h}\operatorname{numel}(T)\operatorname{elementSize}(T),
 \qquad U-\sum_{x\in E} b(x)+b(h)\le B .
 \label{eq:rkbytes}
\end{equation}
Oversized artifacts ($b(h)>B$) bypass insertion into the hot map, which is why consumers re-verify residency under lock after awaiting an asynchronous read future (Algorithm~\ref{alg:rkssd}).

\begin{rkalgorithm}[!ht]{Asynchronous artifact prefetching and demand-load consumption\label{alg:rkssd}}
\begin{algorithmic}[1]
\Require Artifact key $h$, LRU hot map $H$, in-flight future table $F$, and target device $d$
\Procedure{Prefetch}{$h,d$} \Comment{Serialize lookup and future registration under the cache lock}
  \State \textbf{if} $h\in H$ \textbf{then} promote $h$ to MRU position and \Return \code{hbm\us hit}
  \State \textbf{if} $F[h]$ exists and is unfinished \textbf{then} \Return \code{prefetching} with coalesced future $F[h]$
  \State Resolve blob path from \code{HackIDRegistry}, falling back to the deterministic shard path of $h$
  \State \textbf{if} the backing file is absent \textbf{then} \Return \code{ssd\us miss}
  \State $F[h]\gets$ submit background load to $d$ with byte-budgeted LRU admission under Eq.~\eqref{eq:rkbytes}
  \State \Return \code{prefetching} with $F[h]$
\EndProcedure
\Procedure{Consume}{$h,d$} \Comment{Non-blocking wait outside lock with single demand-read fallback}
  \State \textbf{if} $h\in H$ \textbf{then} touch $h$ and \Return $H[h]$
  \State \textbf{if} a pending future $F[h]$ exists \textbf{then} await $F[h]$ outside the cache lock
  \State Re-verify $H$ under the lock and \Return $H[h]$ on a resident hit
  \State Submit one demand load via \Call{Prefetch}{$h,d$} and await its future if returned
  \State \Return resident tensor dictionary $H[h]$ if admitted, otherwise a cache miss
\EndProcedure
\end{algorithmic}
\end{rkalgorithm}

\textbf{Decoupled SSD tier versus live worker HBM pool.}
\code{prefetch\us hack\us ids} invokes \code{prefetch\us batch} $\to$ \code{prefetch\us to\us hbm} (Algorithm~\ref{alg:rkssd}), where background worker threads execute \code{\us load\us tensor\us dict}, pin host staging buffers for asynchronous device transfer, and synchronize HBM publication prior to hot-map admission; \code{resolve\us hack\us kv} calls \code{get\us hbm} on consumption. In \sysname, this \code{safetensors} SSD tier is intentionally decoupled from the online DeepInfer CP8 worker pool: it serves cross-run cold persistence and ultra-long workflow spillover without blocking the inference loop on disk I/O, whereas online multi-agent serving (and all six end-to-end evaluation suites in Section~\ref{sec:experiments}) harvests and borrows CP8-sharded HBM pages directly inside the worker via token-anchor matching (Section~\ref{sec:key:compaction}).

\textbf{Admission and benefit-aware brick routing.}
At the scheduler ingress, \code{NativeOwner} orders incoming requests through \code{CompactionAwareAdmissionQueue}, prioritizing starvation guards, DAG critical-path flags (\code{X-RedKnot-Critical-Path}), and warm \code{run\us id} locality. For single-node and disaggregated execution, \code{BenefitCostTransferRouter.schedule\us bricks} in \code{head\us brick\us router.py} implements Eq.~\eqref{eq:arch_rho_star}: bricks whose estimated recovery overwrite fraction reaches $\rho_b \ge \rho^* = 1 - t_{\mathrm{transfer}}/t_{\mathrm{rebuild}}$ (for $t_{\mathrm{rebuild}}>0$) bypass transfer in favor of local rebuilding, while qualifying bricks stream in strict $\code{P1}\to\code{P4}$ critical-path priority order with layer-deadline cancellation.

\subsection{DeepInfer Prefill Compaction and Deep-Layer KV Reuse}
\label{sec:key:compaction}
\label{sec:key:spatial}
\label{sec:key:pools}

\begin{figure}[!htb]
  \centering
  \includegraphics[width=\textwidth]{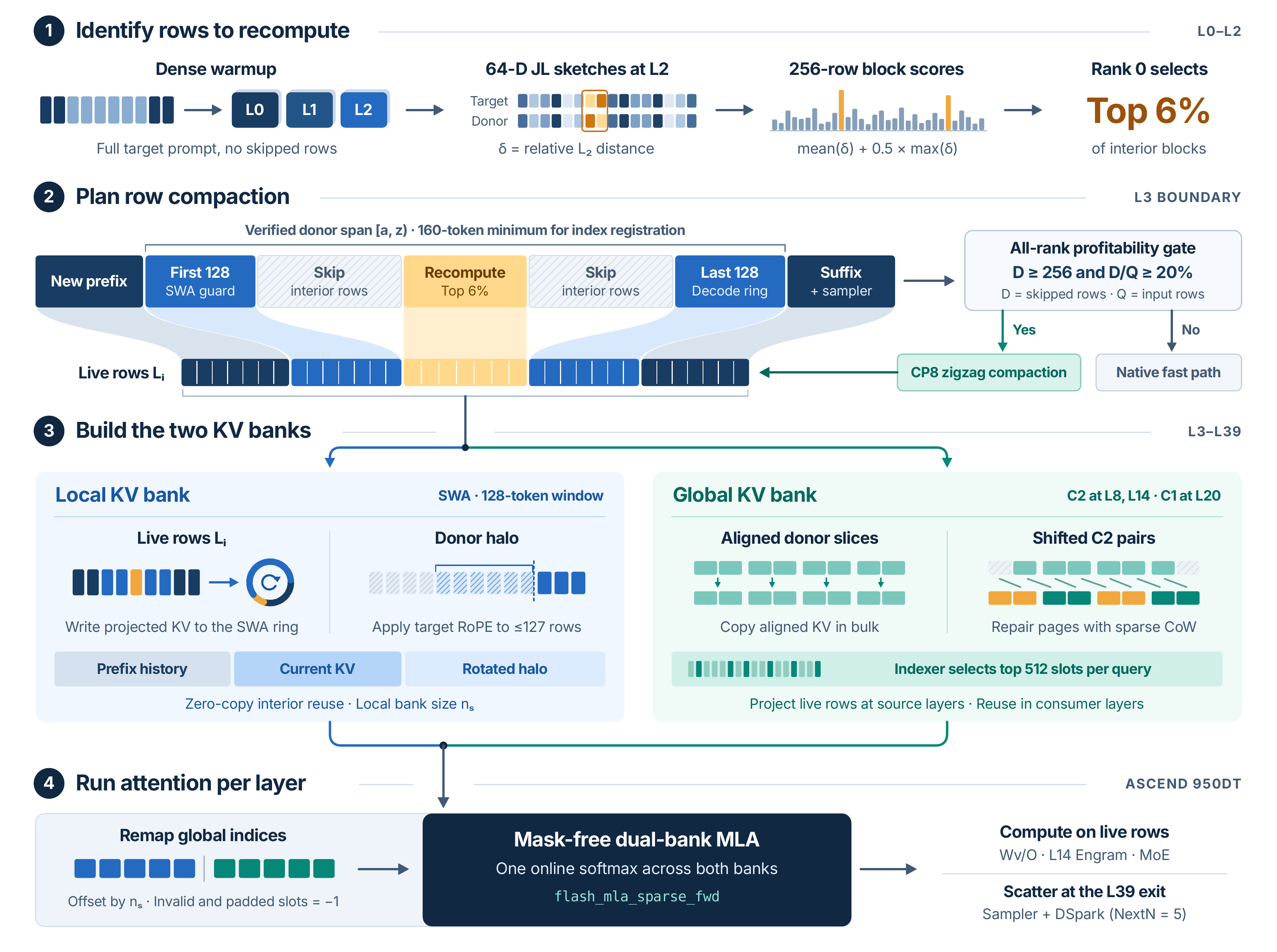}
  \caption{\textbf{End-to-end Layer-3 row compaction and deep-layer (\code{L3}--\code{L39}) dual-bank KV reuse pipeline.} (1)~Dense \code{L0}--\code{L2} warmup scores 64-D JL-sketch relative $\ell_2$ divergence over 256-row blocks, with Rank~0 selecting the top~6\% of interior blocks. (2)~At the \code{L3} boundary, each verified donor span $[a,z)$ retains its first~128 (SWA guard), top~6\% divergent blocks, and last~128 (decode ring) rows; once the all-rank profitability gate ($D\ge 256 \land D/Q\ge 20\%$) passes, CP8 ZigZag compaction extracts live rows $L_i$. (3)~Across \code{L3}--\code{L39}, the Local SWA bank merges prefix history, live $L_i$ rows, and $\le 127$ target-rotated donor halo rows zero-copy, while the Global \code{C2}/\code{C1} bank bulk-copies phase-aligned donor slices, repairs shifted \code{C2} pairs via sparse CoW, and routes \code{top-512} global slots via the sparse indexer. (4)~Per-layer fused dual-bank MLA evaluates one online softmax across both banks on live rows $L_i$ before scattering sampler and DSpark (\code{NextN=5}) outputs at \code{L39} exit.}
  \label{fig:l3_kv_flow}
\end{figure}

Figure~\ref{fig:l3_kv_flow} illustrates the exact end-to-end execution pipeline running inside DeepInfer's prefill worker for DeepSeek-V4.1-Flash, separating two distinct selection mechanisms: (i)~\emph{Layer-3 row compaction} (\code{compute\us compaction.py} and \code{full\us compute\us runtime.py}), which combines symmetric 128-token head/tail boundary guards with Layer-2 JL-sketch divergence blocks to decide which live rows $L_i$ survive deep-layer computation; and (ii)~\emph{deep-layer dual-pool KV reuse} (\code{full\us compute\us attention.py}), which builds the Local SWA KV bank and Global \code{C2}/\code{C1} MLA KV bank independently before fusing both banks inside mask-free dual-bank sparse MLA.

\textbf{Post-tokenization span matching and Layer-3 AST boundary.}
Upon admitting an $N$-token prompt, \code{NativeOwner.\us admit} first queries \code{ParallelNativePrefix} (\code{prefix.begin}) for any exact 128-aligned Fork-CoW prefix length~$P$. Across the uncovered suffix $[P,N-1)$ (reserving token $N{-}1$ for sampling), \code{AutoSpanMatcher} probes an inverted index of 32-token anchors (up to 16 completed donor locations per anchor), extends hits bidirectionally to maximal exact matches, and enforces an index registration floor of \code{min\us span=160} tokens (guaranteeing at least 32 candidate interior tokens beyond a 128-token tail when $H_{\mathrm{eff}}{=}0$). \code{FullComputeRegistry.reusable\us documents} validates material version, \code{run\us id} scope, donor completion receipts, token-slice identity, and 4{,}096-row page readiness.
Prior to weight loading, \code{worker\us bootstrap} installs \code{install\us unfused\us constructor}, \code{install\us native\us prefill\us hook}, and (under \code{pic\us compute\us mode=full}) an in-memory AST hook on \code{DeepseekModel.forward}. During prefill, Layers~\code{L0}--\code{L2} execute densely over all scheduled rows---populating \code{L0}--\code{L1} SWA rings, \code{L1} Engram lookups, and the \code{L2} \code{C2} latent bank and sparse indexer---before invoking \code{FullComputeModelHook.at\us boundary} immediately prior to Layer~\code{L3}. Autoregressive decode bypasses this hook entirely.

\textbf{L2-boundary JL-sketch divergence scoring (\code{select\us divergence\us rows}).}
While symmetric boundary guards restore direct SWA transitions, a divergent role prompt can still perturb semantically pivotal interior tokens (e.g., function headers or bridge entities). At the Layer-3 entrance, \code{extract\us boundary\us sketch} projects each token's \code{L2} hidden vector via a deterministic 64-dimensional Rademacher Johnson-Lindenstrauss (JL) sketch (\code{boundary\us sketch\us dim=64}, stored in BF16 at $\sim$0.3\% of donor HBM). Fresh donors publish their sketch pages via \code{capture\us boundary\us sketch}. On reuse batches, Rank~0 gathers donor sketches across each candidate interior interval $[a+H_{\mathrm{eff}}(a),\, z-W)\cap C_i$ and computes per-token relative $\ell_2$ divergence:
\begin{equation}
  \delta_p = \frac{\|\tilde{h}_p^{\mathrm{tgt}} - \tilde{h}_p^{\mathrm{don}}\|_2}{\max\bigl(\|\tilde{h}_p^{\mathrm{don}}\|_2,\, 10^{-5}\bigr)},
  \qquad
  s_b = \frac{1}{|b|}\sum_{p\in b}\delta_p + 0.5\max_{p\in b}\delta_p .
  \label{eq:jl_divergence}
\end{equation}
Rank~0 partitions the interior into contiguous 8-token-aligned blocks of size \code{selective\us block\us size=256} (aligned to both \code{C2} pairwise pooling and \code{L20} 8-token candidate blocks), ranks blocks by $s_b$, selects the top $\lceil \alpha N_{\mathrm{blk}}\rceil$ blocks ($\alpha{=}\code{selective\us recompute\us ratio}=0.06$, 6\%) into the extra-keep set $E_i$ (\code{extra\us keep\us rows}), and broadcasts the exact kept-document list and $E_i$ across all CP ranks via \code{all\us gather\us object} so every rank builds a bit-identical plan.

\textbf{Keep/skip partition with symmetric guards and profitability gate.}
For each scheduled request~$i$ with active chunk $C_i=[s_i,e_i)$, verified matched spans $\mathcal{M}_i$, sampler/DSpark positions $S_i$, and divergence-selected interior rows $E_i$, \code{prepare\us full\us compute\us plan} in \code{compute\us compaction.py} computes the effective leading boundary guard $H_{\mathrm{eff}}(a)=H{=}128$ whenever a matched span follows a preceding prefix ($a>0$ or \code{material\us start}$>0$, covering the 128-token SWA window straddling the new prefix boundary; $H_{\mathrm{eff}}{=}0$ only at position~0), and marks for physical removal strictly the unguarded interior rows:
\begin{equation}
  D_i = \left(C_i \cap \bigcup_{[a,z)\in\mathcal{M}_i}\bigl[a + H_{\mathrm{eff}}(a),\; z - W\bigr)\right)
        \setminus \bigl([e_i - W,\, e_i) \cup S_i \cup E_i\bigr).
  \label{eq:rkdrop}
\end{equation}
Here $[a, a{+}H_{\mathrm{eff}})$ protects prefix-to-artifact SWA transitions, $[z{-}W, z)$ and $[e_i{-}W, e_i)$ ($W{=}128$) protect trailing live decode SWA rings across span and chunk boundaries, and $E_i$ preserves the top-6\% prefix-sensitive interior blocks. On short spans ($160\text{--}256$ tokens), Eq.~\eqref{eq:rkdrop} gracefully retains all boundary-straddling rows without skipping; on multi-kilotoken shared files (2K--37K tokens), $\sim$85\%--92\% of matched interior rows enter $D_i$. Summing dropped rows $D=\sum_i |D_i|$ over scheduled batch rows $Q=\sum_i |C_i|$, all CP ranks vote collectively to compact iff
\begin{equation}
  D>0,\qquad D\ge R_{\min},\qquad D/Q\ge\gamma_{\min},
  \label{eq:profit_gate}
\end{equation}
with production serving and all experiments calibrated to $(R_{\min},\gamma_{\min})=(256,0.20)$ (Section~\ref{sec:exp:params}). Algorithm~\ref{alg:compaction} summarizes this Layer-3 boundary decision.

\begin{rkalgorithm}[!ht]{Layer-3 boundary compaction with symmetric 128/128 guards and L2 JL-sketch retention\label{alg:compaction}}
\begin{algorithmic}[1]
\Require Active chunks $\{C_i\}$, verified matched spans $\{\mathcal{M}_i\}$, sampler slots $\{S_i\}$, \code{L2} hidden state $h$, donor sketches
\If{batch contains fresh donors}
  \State Extract 64-dim Rademacher JL sketch $\tilde{h}$ of $h$ and publish donor \code{boundary\us sketch} pages
\EndIf
\If{batch contains verified reuse spans} \Comment{\code{select\us divergence\us rows} on Rank~0}
  \State Gather donor sketches over $[a{+}H_{\mathrm{eff}}(a),\, z{-}W)\cap C_i$ and score per-token divergence $\delta_p$ (Eq.~\eqref{eq:jl_divergence})
  \State Partition interior into 8-aligned 256-row blocks; score each block by $s_b = \mathrm{mean}(\delta_b)+0.5\max(\delta_b)$
  \State Select top $\lceil 0.06\,N_{\mathrm{blk}}\rceil$ blocks into $E_i$ and broadcast $(E_i,\text{kept docs})$ to all CP ranks
\EndIf
\State $K\gets[\,]$, \quad $o\gets 0$ \Comment{Construct global surviving keep list $K$ (\code{prepare\us full\us compute\us plan})}
\For{each scheduled request $i$ in batch order (including zero-match requests)}
  \State Compute droppable interior rows $D_i$ via Eq.~\eqref{eq:rkdrop} (retaining head $H_{\mathrm{eff}}{=}128$, tail $W{=}128$, $S_i$, and $E_i$)
  \State Append $o+p-s_i$ to $K$ for each surviving live row $p\in L_i = C_i\setminus D_i$ in ascending order; \quad $o\gets o+|C_i|$
\EndFor
\State Exchange per-rank profitability votes (Eq.~\eqref{eq:profit_gate}: $D\ge 256 \land D/Q\ge 0.20$) and plan digests via \code{all\us gather\us object}
\If{any rank votes false or digests diverge}
  \State \Return uncompacted native batch with inline donor-capture hooks active \Comment{Zero-overhead fast path}
\EndIf
\State Build CP8 ZigZag mirror layout (Eq.~\eqref{eq:cp_mirror}), repack 6 coupled streams via \code{compact\us native\us state}$(K)$, and pin chunk donor pages (\code{pin\us for\us materials})
\end{algorithmic}
\end{rkalgorithm}

\textbf{Concrete example and mixed-batch gating.}
Consider a 4{,}096-token chunk $C_1=[0,4096)$ containing one matched repository file at $[256,3840)$ behind a 256-token role prompt. Because $a{=}256>0$, Eq.~\eqref{eq:rkdrop} retains head guard $[256,384)$ (128 rows) and tail guard $[3712,3840)$ (128 rows). The 3{,}328-token interior $[384,3712)$ divides into thirteen 256-row blocks; \code{select\us divergence\us rows} retains the single highest-divergence block ($\lceil 0.06{\times}13\rceil{=}1$, 256 rows) in $E_1$, leaving $D_1 = 3{,}328 - 256 = 3{,}072$ dropped rows ($75.0\%$), easily passing Eq.~\eqref{eq:profit_gate}. Conversely, if four zero-match 4{,}096-token chunks are co-scheduled alongside one short matched span yielding $D/Q = 15\% < 0.20$, Eq.~\eqref{eq:profit_gate} keeps the step on the native uncompacted fast path rather than paying collective repack overhead for low batch-wide yield.

\textbf{Context-parallel ZigZag mirror layout and coupled six-stream compaction.}
Across $R{=}8$ context-parallel ranks, let $m_i=|L_i|=|C_i\setminus D_i|$ denote request~$i$'s surviving live rows, $u_i=\sum_{j<i}m_j$ its compact prefix offset, and $w_i=\lceil m_i/(2R)\rceil$ the half-rank block width (aligned to \code{cp\us layout\us compress\us ratio=2} for \code{C2}). To balance causal attention triangle workloads across ranks, \code{make\us compact\us cp\us layout} assigns symmetric front/back blocks $b\in\{r,2R-1-r\}$ to rank~$r$:
\begin{equation}
 c_i(b,t)=
 \begin{cases}
 u_i+bw_i+t & \text{if } bw_i+t<m_i,\\
 -1 & \text{for padding } (0\le t<w_i).
 \end{cases}
 \label{eq:cp_mirror}
\end{equation}
Each valid slot $c\ge 0$ maps back to original batch row $K[c]$, preserving true sequence coordinates for causal masking and RoPE angles. During repacking, \code{\us SelectedTransport.local} gathers $n_r$ surviving rows from source rank~$r$ in a single \code{all\us gather\us into\us tensor}, bounding total gather and GEMM-layout padding by
\begin{equation}
  P_{\rm gather}=R\max_r n_r-\sum_r n_r,\qquad
  P_{\rm layout}=2R\sum_i w_i-\sum_i m_i .
  \label{eq:rkpad}
\end{equation}
\code{compact\us native\us state} atomically repacks six coupled execution streams---hidden activations, FP8 quantization scales, four-stream lazy mHC residuals, cross-layer MLA carrier metadata, \code{L14} 4-gram Engram feature indices (\code{selected\us engram\us hook}), and \code{L37}--\code{L39} DSpark (\code{NextN=5}) speculative slots---while invalidating stale \code{cp\us compress\us plan}, \code{cp\us compress\us qlens}, and \code{prefill\us kv\us index} caches. At \code{L39} exit, \code{finish} scatters surviving outputs back to native sampler coordinates and records \code{operator\us verified\us deep\us skipped\us tokens} on Rank~0 for accuracy auditing (Section~\ref{sec:exp:accuracy}).

\textbf{How deep-layer Local KV (SWA) and Global KV (\code{C2}/\code{C1}) are computed and reused.}
Once Layer~3 compacts the batch to live rows $L_i=C_i\setminus D_i$, every deep layer $\ell \in \{\code{L3},\dots,\code{L39}\}$ executes \code{deep\us attention} in \code{full\us compute\us attention.py} (Figure~\ref{fig:l3_kv_flow} Stage~3 and Algorithm~\ref{alg:deep_kv}) with strictly decoupled compute and reuse semantics across the two KV banks:

\begin{enumerate}
  \item \textbf{Local KV Bank (SWA, $W{=}128$, per-layer \code{L3}--\code{L39}): compute only $L_i$, reuse interior zero-copy, reconstruct $\le$127-row boundary halo.}
  Each deep layer projects \code{Q-A} and \code{SWA KV-A} strictly on the live rows $L_i$ (new prefix, first~128 guard, top-6\% divergent blocks, last~128 decode ring, and suffix). \code{\us prepare\us swa\us kv} normalizes, applies RoPE, FP8-casts these rows into \code{current}, and writes them into the request's live \code{swa\us cache} ring at \code{slot\us mapping\us store\us swa[$L_i$]}. Skipped interior rows $D_i$ are \emph{never projected or copied}. However, the earliest live query immediately following any skipped interval (e.g., entering a retained 256-row divergence block or the last-128 tail guard) still attends backward up to $W{-}1{=}127$ positions into the skipped span. \code{\us get\us swa\us halo\us plan} computes the exact minimal missing donor positions for each donor interval~$A$:
  \begin{equation}
    H_{i,A}=\left(A\cap C_i\cap\bigcup_{p\in L_i}[p-W+1,\,p+1)\right)\setminus L_i .
    \label{eq:swa_halo}
  \end{equation}
  \code{build\us swa\us bank} gathers only those $\le 127$ canonical pre-RoPE rows from donor \code{swa\us normalized} 4{,}096-row pages, invokes \code{prepare\us halo} to rotate them to target sequence coordinates and align FP8 scales, assembles a compact $n_S$-row SWA bank \code{[Prefix history | Current KV | Rotated halo]}, and remaps \code{kv\us swa\us full\us index} onto the bank (verifying via a device assertion that zero local SWA dependencies are missing). All other skipped interior SWA pages remain untouched and shared read-only across concurrent subagents.

  \item \textbf{Global KV Bank (MLA \code{C2} at \code{L8}/\code{L14}, \code{C1} at \code{L20}; shared across consumer bands): bulk-copy aligned slices + parity/boundary sparse CoW + sparse indexer \code{top-512}.}
  Global MLA latents are produced only at source layers (\code{L8}, \code{L14} with pairwise ratio $r{=}2$; \code{L20} with ratio $r{=}1$; note \code{L2} already ran densely in Stage~1). Non-source consumer layers directly reuse \code{ctx.global\us banks[source]} loaded once per source band with zero recomputation. At each source layer, only live rows $L_i$ execute \code{shared\us hidden\us kv\us proj} to yield \code{online\us raw}; \code{build\us target\us global} then assembles the complete target-length canonical global bank into \code{ca\us cache} and \code{ica\us cache} through two paths:
  \begin{itemize}
    \item \emph{Aligned donor slices fast path ($\sim$80\%--90\% of groups):} Let target token $p$ in matched span $[a,z)$ map to donor offset $\phi(p)=m+p-a$. Any target group $[rg,\, r(g+1))$ that contains zero live rows from $L_i$ and satisfies donor page phase alignment
    \begin{equation}
      \bigl(\phi(rg)-p_0\bigr)\bmod r = 0
      \label{eq:c2_parity}
    \end{equation}
    bulk-copies donor \code{global\us prenorm} pages via contiguous vectorized slices without invoking projections or normalization. At \code{L20} (\code{C1}, $r{=}1$), Eq.~\eqref{eq:c2_parity} holds unconditionally and \code{global\us prenorm} aliases \code{global\us raw} directly, halving \code{L20} global HBM storage.
    \item \emph{Shifted \code{C2} pairs and boundary repair path:} Groups that touch any live row $L_i$, straddle chunk carry boundaries, or experience odd prefix-length shift at \code{C2} ($(\phi(2g)-p_0)\bmod 2 = 1$) are collected by \code{\us emit\us affected\us group}: each token slot pulls from \code{online\us raw} (if live), \code{ca\us state} (if carried from the prior chunk), or donor \code{global\us raw} pages (if skipped), then runs \code{forward\us pre\us norm} and writes exclusively to request-private pages via sparse page-level CoW (\code{prepare\us write}).
  \end{itemize}
  Finally, at each layer carrying a local sparse indexer (\code{module.has\us local\us index}), \code{module.index\us attn} scores live queries $L_i$ against the repaired global \code{ica\us cache} and selects \code{cross.topk\us indices} (\code{topk=512}), which downstream sparse consumer layers within the same band reuse directly.
\end{enumerate}

\begin{rkalgorithm}[!ht]{Deep-layer (\code{L3}--\code{L39}) Local SWA \& Global \code{C2}/\code{C1} KV reuse and fused attention (\code{deep\us attention})\label{alg:deep_kv}}
\begin{algorithmic}[1]
\Require Compacted activations on live rows $L_i$, CP8 mirror layout, live caches (\code{swa\us cache}, \code{ca\us cache}, \code{ica\us cache}), pinned donor pages
\State Project \code{Q-A}, \code{SWA KV-A} (\code{swa\us raw}), and query \code{Q-B} ($q, q_{\mathrm{idx}}$) strictly on live rows $L_i$
\If{layer $\ell$ is a global KV source (\code{L8}/\code{L14} \code{C2} $r{=}2$, or \code{L20} \code{C1} $r{=}1$)} \Comment{\textbf{Global KV Bank}}
  \State Project \code{online\us raw} on $L_i$ via \code{shared\us hidden\us kv\us proj} and gather across CP8
  \State \textbf{Aligned donor slices} (no $L_i$ overlap $\land$ Eq.~\eqref{eq:c2_parity}): vectorized bulk slice copy from donor \code{global\us prenorm} pages
  \State \textbf{Shifted / affected groups}: assemble \code{online\us raw} + \code{ca\us state} + donor \code{global\us raw} $\to$ \code{forward\us pre\us norm} $\to$ sparse CoW to \code{ca\us cache}/\code{ica\us cache}
  \State Capture fresh donor \code{global\us raw} and \code{global\us prenorm} shards (at \code{L20}, alias \code{global\us prenorm} $\equiv$ \code{global\us raw})
\EndIf
\If{\code{module.has\us local\us index}} \Comment{\textbf{Sparse Indexer Routing (top-512)}}
  \State Run \code{index\us attn} on repaired \code{ica\us cache} $\to$ \code{cross.topk\us indices} (\code{topk=512} global slots per query)
\EndIf
\State Normalize/RoPE/cast \code{swa\us raw} into \code{current} and write to live \code{swa\us cache} ring at \code{slot\us mapping[$L_i$]} \Comment{\textbf{Local KV Bank}}
\State Gather only $\le 127$ pre-RoPE halo rows $H_{i,A}$ (Eq.~\eqref{eq:swa_halo}) from donor \code{swa\us normalized} pages $\to$ \code{prepare\us halo} (target RoPE + FP8)
\State Assemble compact SWA bank ($n_S$ rows: \code{[Prefix history | Current KV | Rotated halo]}) and remap \code{kv\us swa\us full\us index}
\State Load shared \code{global\us kv} once per source band into \code{ctx.global\us banks[source]} (evicting expired bands)
\State Dispatch \code{run\us dual\us bank\us sparse\us attention} on Ascend~950DT or NVIDIA~H200 (Section~\ref{sec:key:kernels}, Eq.~\eqref{eq:rksoftmax})
\State \Return compacted \code{\us wv\us and\us o\us proj} output on $L_i$ (feeding compacted \code{L14} Engram and MoE \code{grouped\us gemm})
\end{algorithmic}
\end{rkalgorithm}

\subsection{Dual-Backend Operator Optimizations: Huawei Ascend 950DT and NVIDIA H200}
\label{sec:key:kernels}

\begin{figure}[!ht]
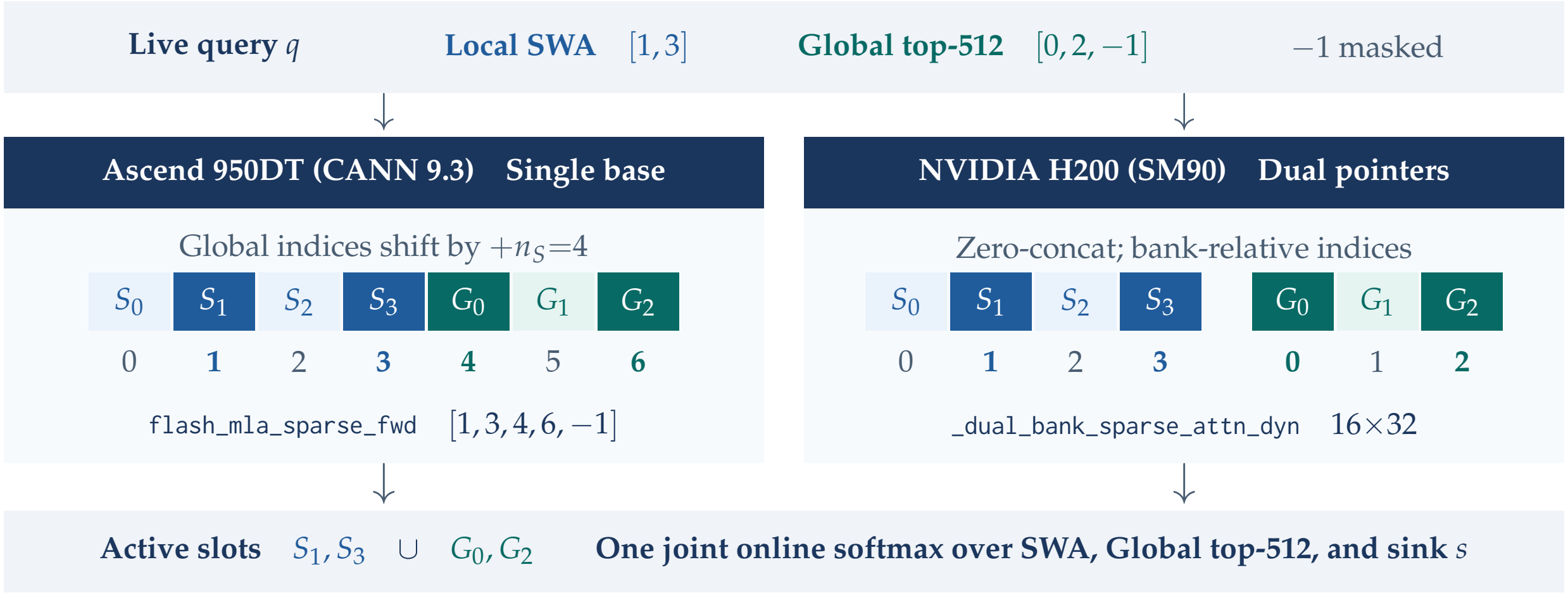

\centering
\rkBanksDual
\caption{\textbf{Dual-bank mask-free sparse MLA dispatch across Huawei Ascend~950DT (CANN~9.3) and NVIDIA H200 (SM90).} Dark cells denote the four active KV rows attended by a live query $q\in L_i$; numbers beneath cells show physical bank indices. Ascend~950DT shifts valid global \code{top-512} indices by $+n_S$ into one logical address range for Ascend~C \code{flash\us mla\us sparse\us fwd}, whereas NVIDIA H200 reads both banks zero-concat via dual pointers inside Triton \code{\us dual\us bank\us sparse\us attn\us dyn}.}
\label{fig:rkbanks}
\end{figure}

Turning Layer-3 row compaction and dual-bank KV reuse into near-linear wall-clock speedup requires hardware-specialized attention, indexer, projection, and MoE kernels that avoid head-heterogeneous attention masks and redundant KV memory copies. Across both accelerator families, \code{\us execute\us native\us fused\us attention} dispatches live queries $q\in L_i$, the $n_S$-row compact SWA bank, the repaired global MLA bank, and sparse index tables through \code{accel\us backend.run\us dual\us bank\us sparse\us attention} to evaluate one unified single-denominator online softmax over all valid local SWA and global \code{top-512} slots $\mathcal{J}$ (Figure~\ref{fig:rkbanks}):
\begin{equation}
 o=\frac{\sum_{j\in\mathcal J}\exp(z_j)\,v_j}
         {\exp(s)+\sum_{j\in\mathcal J}\exp(z_j)},
 \qquad z_j = \alpha q^\top k_j,
 \label{eq:rksoftmax}
\end{equation}
where $s$ is the per-head attention-sink logit. Normalizing both banks under a single partition denominator is essential: independent bank normalization would distort global-to-local attention mass whenever a new role prompt shifts global logits. Below we detail our two dedicated operator stacks targeting \textbf{Huawei Ascend~950DT (CANN~9.3)} and \textbf{NVIDIA H200 (Hopper SM90)}.

\subsubsection{Huawei Ascend 950DT Operator Optimizations (CANN 9.3)}
\label{sec:key:ascend}

Huawei Ascend~950DT (91.75\,GiB usable HBM, 3.2\,TB/s bandwidth, 540\,TFLOPS effective prefill compute, 220\,GB/s HCCS/HCCL mesh) executes on decoupled \textbf{AI Cube (AIC)} matrix engines and \textbf{AI Vector (AIV)} SIMD units communicating through on-chip Unified Buffer (UB) SRAM. Our Ascend~950DT operator stack co-designs five kernel-level optimizations around this Cube--Vector hierarchy:

\begin{enumerate}
  \item \textbf{Single-base mask-free fused sparse MLA (\code{flash\us mla\us sparse\us fwd}).}
  On Ascend~950DT, \code{run\us dual\us bank\us sparse\us attention} places global MLA rows immediately behind the $n_S$-row compact SWA bank in one logical address space, shifts valid \code{top-512} global indices by $+n_S$ while masking invalid slots and CP padding to $-1$ via \code{valid\us token\us mask}, and invokes DeepInfer's native Ascend~C \code{prefill\us attn\us varlen\us sparse} (\code{flash\us mla\us sparse\us fwd}~\cite{li2025flashmla,huawei2026cann}). Inside the Da~Vinci core, AIC matrix tiles ($QK^\top$ and $PV$) pipeline directly against AIV online-softmax rescaling in UB SRAM under Eq.~\eqref{eq:rksoftmax}, eliminating explicit per-head masks and intermediate attention-score HBM traffic.

  \item \textbf{SIMD FP32 sparse MQA indexer accumulation (\code{DeepGEMM-Ascend} FP32 MQA patch).}
  In stock \code{DeepGEMM-Ascend}, multi-head MQA logit reduction in \code{mqa\us logits.hpp} accumulates head scores directly in BF16, causing truncation drift that can flip near-tied \code{top-512} candidate blocks after Layer-3 compaction. Our Ascend~C SIMD kernel patch (\code{\us\us simd\us vf\us\us} \code{vf\us mqa\us logits\us reduce}) converts per-head weights via \code{asc\us bfloat162float}, unrolls aligned FP32 UB vector loads (\code{asc\us loadalign\us postupdate}) into split low/high FP32 accumulators (\code{sum\us lo}, \code{sum\us hi} under \code{mask\us b32}), fuses optional ReLU (\code{asc\us relu}) and vector FMA (\code{asc\us mula}), and rounds to BF16 only at final UB store (\code{vf\us mqa\us logits\us store\us bf16}). This preserves exact FP32 top-$k$ candidate ordering at zero observable latency regression.

  \item \textbf{Fused Norm--RoPE--Hadamard--FP8 epilogue and CP SWA index un-remapping.}
  For surviving SWA rows $L_i$ and pre-RoPE boundary halos (\code{prepare\us halo}), \code{resolve\us fused\us transform} binds DeepInfer's TileLang/Ascend~C fused kernel (\code{fused\us norm\us rope\us hadamard\us cast\us store\us kvcache}), fusing RMSNorm, target-position RoPE, Hadamard/FP8 scale quantization, and ring-slot scatter inside one UB pass instead of four separate HBM round-trips. Because DeepInfer on Ascend~950DT remaps \code{kv\us swa\us full\us index} into CP rank order (\code{expand\us swa\us index\us with\us cp\us remap}), \code{unremap\us cp\us swa\us indices} inverts \code{mirror\us cp\us reverse\us index} back to original varlen coordinates entirely on NPU via vectorized \code{index\us copy\us} without host synchronization.

  \item \textbf{Compacted Cube GEMM and MoE \code{grouped\us gemm} contraction.}
  \code{v41\us producer.install\us unfused\us constructor} keeps \code{Q-A} and \code{SWA KV-A} projections unfused so halo projection decouples from query GEMMs. Across all 8 CP ranks, \code{DeepGEMM-Ascend} dense projections (\code{bf16\us gemm\us nt} / \code{fp8\us fp4\us gemm\us nt}), \code{\us wv\us and\us o\us proj} (\code{fp8\us einsum}), and \code{routed\us experts\us forward} MoE \code{\us grouped\us gemm} size their M-dimension strictly to the $M{=}2\sum_i w_i$ compacted live rows per rank (leaving decode-only fast paths untouched).

  \item \textbf{ACLNN view-safety guards and CANN workspace hygiene.}
  To prevent Ascend \code{aclnnIndexSelect} (\code{EZ9999}) faults on non-zero \code{storage\us offset()} sliced donor views and 1-byte FP8 dtypes, \code{safe\us index\us select} adds a zero-copy stride-0 broadcast fast path, materializes offset views on NPU, and reinterprets FP8 tensors as zero-copy \code{uint8} views (with \code{safe\us masked\us fill\us} similarly using \code{int8} views). Prior to local indexer allocation, \code{trim\us npu\us allocator\us cache} flushes idle PyTorch NPU caching blocks whenever reserved HBM exceeds allocated HBM by $>256$\,MiB, preventing CANN workspace fragmentation under sustained $B{=}16$ concurrency.
\end{enumerate}

\subsubsection{NVIDIA H200 Operator Optimizations (Hopper SM90)}
\label{sec:key:nvidia}

NVIDIA H200 (141\,GiB HBM3e, 4.8\,TB/s memory bandwidth, 900\,GB/s NVLink-4, Hopper SM90 Tensor Cores with asynchronous WGMMA and Tensor Memory Accelerator [TMA]) exhibits a distinct memory-and-synchronization profile where copying 32K--64K global KV banks across 37 layers or breaking 16-byte TMA scale alignment dominates tail overhead. Our H200 SM90 operator stack introduces four GPU-native optimizations:

\begin{enumerate}
  \item \textbf{Zero-concat dynamic dual-bank Triton kernel (\code{\us dual\us bank\us sparse\us attn\us dyn}).}
  Instead of concatenating the $n_S$-row SWA bank with a 32K--64K Global MLA bank across all 37 deep layers (which wastes $\sim$2.4\,GiB of HBM copy traffic per prefill pass and forces index offsetting), \code{run\us dual\us bank\us sparse\us attention} dispatches a single-pass dual-pointer Triton~\cite{tillet2019triton} kernel on SM90 ($D{=}512$, \code{HAS\us EXTRA=True}, grid $(M,\lceil H/16\rceil)$, tile $B_H{=}16\times B_T{=}32$, \code{num\us warps=8}; Algorithm~\ref{alg:sm90_softmax}). Each CTA loads $q$ once into registers/SRAM and streams 32-slot KV tiles sequentially from \code{swa\us kv} (pointer \code{K}) and \code{global\us kv} (pointer \code{EXTRA}) using bank-relative indices. Crucially, passing bank capacities and strides (\code{CAPACITY}, \code{ECAPACITY}, \code{TOPK}, \code{ETOPK}) as runtime scalars rather than \code{tl.constexpr} eliminates Triton JIT recompilation spikes across dynamic multi-agent prompt lengths while computing $QK^\top$ and $PV$ on Hopper BF16 Tensor Cores with FP32 online-softmax accumulators and fused head sink \code{SINK}.

  \item \textbf{TMA-aligned FP8 compacted projections and persistent Hopper WGMMA MoE.}
  On H200, compacted dense linear layers (\code{fp8\us fp4\us gemm\us nt}) and MoE \code{\us grouped\us gemm} operate strictly on the $M{=}2\sum_i w_i$ surviving rows per rank via Hopper WGMMA asynchronous warp-group pipelines. Because arbitrary Layer-3 skip counts can produce non-multiple surviving row counts, \code{\us wv\us and\us o\us proj} enforces \textbf{16-byte TMA-aligned FP8 block-scale strides} in \code{fp8\us einsum}, avoiding unaligned TMA descriptor faults and maintaining full HBM3e throughput across irregular compacted batches.

  \item \textbf{SM90 paged decode indexer row-indexing fix (\code{install\us sm90\us paged\us indexer\us fix}).}
  Under multi-sequence DSpark/DFlash speculative batches (\code{NextN=5}), stock DeepInfer \code{sm90/indexer.py} indexes \code{BLOCK\us TABLE} by \code{sequence\us id} rather than \code{row\us id}, corrupting candidate block lookups when placeholder rows accompany compacted batches. Our runtime Triton patch rewrites \code{sm90.indexer} (supporting \code{decode\us e2m1} and \code{decode\us ue8m0} microscaling with 16-byte row-stride alignment on \code{fp8\us fp4\us sparse\us mqa\us logits}) to address \code{BLOCK\us TABLE} strictly by row index on both baseline and \sysname arms.

  \item \textbf{NVLink-4 CP8 ZigZag repacking and asynchronous host-pinned staging.}
  Exploiting H200's 900\,GB/s NVLink-4 interconnect and 141\,GiB HBM3e headroom, \code{CP8} ZigZag state repacking (\code{all\us gather\us into\us tensor} over NCCL) completes in sub-millisecond collectives, while CUDA pinned host staging buffers overlap background SSD prefetch (Algorithm~\ref{alg:rkssd}) on dedicated copy streams without stalling compute warps.
\end{enumerate}

\begin{rkalgorithm}[!ht]{Zero-concat dual-bank online softmax in the NVIDIA H200 (SM90) Triton kernel (per CTA)\label{alg:sm90_softmax}}
\begin{algorithmic}[1]
\Require Live query tile $q$ ($B_H{\times}D$, $B_H{=}16, D{=}512$), scale $\alpha$, Local bank $(K,\mathrm{IDX},C_S)$ and Global bank $(G,\mathrm{EIDX},C_G)$ with runtime capacities/strides, optional sink $s$
\State $(m,\ell,u)\gets(-\infty,\,0,\,0)$ in FP32 registers \Comment{Running max, partition denominator, output accumulator}
\For{bank $b \in \{\text{Local SWA }(K,\mathrm{IDX},C_S),\; \text{Global MLA }(G,\mathrm{EIDX},C_G)\}$} \Comment{Zero-concat dual-pointer loop}
  \For{each $B_T{=}32$-slot tile $T$ up to bank length}
    \State Load slot indices $\sigma_T$; mask invalid slots ($\sigma_T<0 \lor \sigma_T\ge C_b$); load $K_T$ directly from bank~$b$
    \State $z\gets\alpha\,\mathrm{tl.dot}(q, K_T^\top)$ with masked slots set to $-\infty$ \Comment{Hopper BF16 Tensor Core}
    \State $m'\gets\max(m,\max z)$, \quad $a\gets\exp(m-m')$, \quad $w\gets\exp(z-m')$
    \State $\ell\gets a\ell + \sum w$, \quad $u\gets a u + \mathrm{tl.dot}(\mathrm{BF16}(w), K_T)$ \Comment{FP32 accumulation}
    \State $m\gets m'$
  \EndFor
\EndFor
\If{head attention sink $s$ is enabled}
  \State $m'\gets\max(m,s)$, \quad $a\gets\exp(m-m')$, \quad $(u,\ell)\gets\bigl(au,\,a\ell+\exp(s-m')\bigr)$
\EndIf
\State Store $u/\ell$ (zeroing CP padding via \code{valid\us token\us mask}) and log-sum-exp $\mathrm{LSE}$ to HBM3e
\end{algorithmic}
\end{rkalgorithm}

While \sysname maintains production-grade operator stacks for both Huawei Ascend~950DT and NVIDIA H200, all end-to-end experimental evaluations in Section~\ref{sec:experiments} are conducted exclusively on our production \textbf{8$\times$ Huawei Ascend~950DT} cluster.

\clearpage
\section{Experiments}
\label{sec:experiments}

We evaluate \sysname on an \textbf{8$\times$ Huawei Ascend~950DT} NPU cluster serving \textbf{DeepSeek-V4.1-Flash} atop \textbf{DeepInfer}, comparing cross-prefix deep-state reuse directly against exact prefix caching (\code{Prefix Caching}) across ten diverse multi-agent frameworks and datasets. Each study selects the appropriate framework coverage for its evaluation objective: all ten frameworks for full-trajectory $B{=}1$ throughput (Section~\ref{sec:exp:throughput}), the eight frameworks with deterministic automated scoring for strict paired accuracy (Section~\ref{sec:exp:accuracy}), eight representative coding, research, and collaboration frameworks for high-concurrency latency and timed task throughput (Sections~\ref{sec:exp:latency}--\ref{sec:exp:tasks}), and three long-context length tiers (20K, 32K, and 37.1K) for HBM and single-node KV transfer profiling (Section~\ref{sec:exp:memory}). Section~\ref{sec:exp:setup} summarizes the complete hardware and software environment in a unified specification table. Sections~\ref{sec:exp:accuracy}--\ref{sec:exp:params} then present six self-contained experimental studies---each structured explicitly into \emph{Experimental Setup}, \emph{Quantitative Data Analysis}, and \emph{Sources of Gains}:
\begin{enumerate}
  \item \textbf{Multi-Agent Task Accuracy Fidelity} (Section~\ref{sec:exp:accuracy}, Figure~\ref{fig:exp1_accuracy}): Strict paired task quality across eight multi-agent frameworks (\code{ChatEval}, \code{AutoGen}, \code{Claude Code}, \code{Pi Agent}, \code{OpenCode}, \code{RepoQA}, \code{Society-of-Mind}, and \code{CAMEL}).
  \item \textbf{Single-Task ($B{=}1$) Multi-Agent Serving Throughput (QPS)} (Section~\ref{sec:exp:throughput}, Figure~\ref{fig:exp2_qps}): Normalized serving throughput speedup over \code{Prefix Caching} across ten multi-agent frameworks and benchmarks.
  \item \textbf{Concurrency Latency Scaling ($B \in \{1,2,4,8,16,32\}$)} (Section~\ref{sec:exp:latency}, Figure~\ref{fig:exp3_latency}): End-to-end latency trajectories across six batch-size tiers on eight representative coding, research, and collaborative agent workflows.
  \item \textbf{Fixed-Time-Window Completed Task Throughput ($B{=}16$)} (Section~\ref{sec:exp:tasks}, Figure~\ref{fig:exp4_tasks}): Paired comparison of completed tasks within a fixed 10-minute sampling window across eight frameworks under high concurrency.
  \item \textbf{Concurrent HBM KV Scaling and Single-Node KV Transfer After TP-Head Separation} (Section~\ref{sec:exp:memory}, Figure~\ref{fig:exp5_hbm_transfer}): Per-rank HBM residency growth across $B \in \{1,2,4,8,16\}$ and single-node KV transfer traffic reduction after TP-Head separation on \code{OpenCode}, \code{Pi Agent}, and \code{GPT-Researcher}.
  \item \textbf{Key System Parameter Sensitivity and Default Calibration} (Section~\ref{sec:exp:params}, Figure~\ref{fig:exp6_parameters}): Sensitivity sweeps over page granularity (\code{full\us pic\us page\us rows}), compaction skip-ratio gating (\code{min\us compaction\us skip\us ratio}), global-head recomputation budget, and anchor stride, deriving verified production defaults.
\end{enumerate}

\subsection{Experimental Setup: Hardware and Software Environment}
\label{sec:exp:setup}

All experiments are conducted exclusively on an \textbf{8$\times$ Huawei Ascend~950DT} NPU server node running \textbf{DeepSeek-V4.1-Flash} atop \textbf{DeepInfer}. Each Ascend~950DT NPU provides \textbf{91.75\,GiB} of usable HBM (734\,GiB aggregate node HBM, 3.2\,TB/s per-device memory bandwidth, and 540\,TFLOPS effective prefill compute) interconnected over a 220\,GB/s intra-node HCCS/HCCL fabric and hosted by a dual-socket Kunpeng \code{aarch64} server with pinned host DRAM and local NVMe staging storage. Table~\ref{tab:hw_sw_stack} details the exact hardware specifications, software stack versions, model parameters, baseline versus \sysname runtime configurations, and evaluated multi-agent benchmarks.

\begin{table}[!htb]
\centering
\caption{Hardware and software environment specification on the 8$\times$ Huawei Ascend~950DT testbed.}
\label{tab:hw_sw_stack}
\footnotesize
\setlength{\tabcolsep}{4.0pt}
\begin{tabularx}{\textwidth}{L{3.15cm} L{4.25cm} Y}
\toprule
\textbf{Category} & \textbf{Component / Parameter} & \textbf{Specification / Version} \\
\midrule
\multirow{4}{*}{\textbf{Hardware Platform}}
  & Accelerator Cluster & \textbf{8$\times$ Huawei Ascend~950DT} NPU (91.75\,GiB usable HBM/NPU; 734\,GiB total) \\
  & Compute \& Memory BW & 540\,TFLOPS effective prefill compute / NPU; 3.2\,TB/s HBM bandwidth / NPU \\
  & Intra-Node Interconnect & 220\,GB/s HCCS / HCCL full-mesh collective fabric \\
  & Host CPU \& Storage & Dual-socket Kunpeng \code{aarch64}, pinned host DRAM, local NVMe SSD staging \\
\midrule
\multirow{4}{*}{\textbf{Software Stack}}
  & NPU Toolkit \& Runtime & \textbf{CANN~9.3.0.P256}, HCCL, \code{torch-npu}, Linux \code{aarch64} \\
  & Attention \& GEMM Kernels & Ascend~C fused \code{flash\us mla\us sparse\us fwd}; \code{DeepGEMM-Ascend} (with FP32 MQA accumulation patch) \\
  & Serving Engine & \textbf{DeepInfer} + \sysname runtime \\
  & Protocol Attachment & \code{DualProtocolProxy} (OpenAI/Anthropic compatible; deterministic greedy control) \\
\midrule
\multirow{3}{*}{\textbf{Model \& Serving}}
  & Foundation Model & \textbf{DeepSeek-V4.1-Flash-1017} (40L: L0--L39 SWA $W{=}128$; L2--L19 \code{C2}, L20--L39 \code{C1}, \code{topk=512}) \\
  & Parallelism \& Scheduler & \code{CP8/EP8/DP1}, \code{max\us model\us len=131{,}072}, \code{max\us num\us seqs=16} active slots (FCFS queue above 16), 8{,}192 tok/step, \code{NextN=5} DSpark \\
  & Decoding Policy & \code{thinking\us mode=thinking}, \code{reasoning\us effort=75}, \code{temperature=0.0}, \code{top\us p=1.0} \\
\midrule
\multirow{3}{*}{\textbf{A/B Runtime Arms}}
  & Arm~A: \code{Prefix Caching} & \code{native\us prefix\us only}, 4\,GiB Fork-CoW prefix cache, \code{gpu\us memory\us utilization=0.70} \\
  & Arm~B: \sysname & \code{native\us prefix\us plus\us unified}, \code{pic\us compute\us mode=full}, \code{full\us pic\us page\us rows=4096} \\
  & Compaction \& HBM Policy & $\gamma_{\min}{=}0.20$ ($R_{\min}{=}256$), $k{=}3$ shallow layers, 128/128 guards, 256@6\% L2-JL blocks, \code{auto\us hbm} (4\,GiB reserve) \\
\midrule
\multirow{2}{*}{\textbf{Multi-Agent Suites}}
  & Coding \& Repo Agents & \code{OpenCode} (SWE-Pro V2), \code{Claude Code} (SWE-Pro V2), \code{Pi Agent} (SWE-Pro V2), \code{ChatDev} (DevBench), \code{RepoQA} (ReactPy) \\
  & Research \& Debate Agents & \code{GPT-Researcher} (DeepResearch), \code{AutoGen} (LongBench), \code{ChatEval} (FairEval), \code{Society-of-Mind} (MuSiQue), \code{CAMEL} (BroadQA) \\
\bottomrule
\end{tabularx}
\end{table}

\textbf{Controlled A/B methodology and deterministic gates.}
To isolate the net impact of cross-prefix deep-state reuse atop active exact-prefix caching, both experimental arms run on the identical 8$\times$ Ascend~950DT node, checkpoint weights, 4\,GiB native Fork-CoW prefix cache, 900\,s task idle TTL, and greedy decoding policy (\code{temperature=0.0}, \code{top\us p=1.0}). Prior to collecting end-to-end benchmarks, every release passes single-NPU FP32 attention parity (\code{max\us abs\us err} $< 10^{-3}$), 46/46 offline and multi-rank collective unit tests, odd-parity \code{C2} alignment stress tests, and zero-leak HBM eviction verification (0.0\,MiB residue across all eight Ascend~950DT NPUs within 0.20\,s of task release).
\FloatBarrier

\subsection{Multi-Agent Task Accuracy Fidelity}
\label{sec:exp:accuracy}

\textbf{Experimental setup.}
This evaluation tests whether physical Layer-3 row compaction and decoupled global/local KV reuse preserve downstream reasoning quality across diverse multi-agent workflows on 8$\times$ Huawei Ascend~950DT. We run strictly paired A/B evaluations comparing \code{Prefix Caching} (Arm~A) against \sysname (Arm~B) across eight representative multi-agent frameworks spanning four distinct task archetypes: multi-referee evaluation (\code{ChatEval} on FairEval, measured by human agreement \%), multi-hop document synthesis (\code{AutoGen} on LongBench, token F1 \%), autonomous software engineering (\code{Claude Code}, \code{Pi Agent}, and \code{OpenCode} on SWE-Pro~V2, abbreviated SWE-Pro in figures, verified patch resolution \%), repository code localization (\code{RepoQA} on ReactPy, localization accuracy \%), multi-agent debate (\code{Society-of-Mind} on MuSiQue, debate QA F1 \%), and dual-role collaborative QA (\code{CAMEL} on BroadQA, QA F1 \%). Every framework executes deterministically at \code{temperature=0.0} with \code{reasoning\us effort=75}, using \sysname's default recovery configuration ($k{=}3$ dense shallow layers, 128-token symmetric head/tail guards, and 256-row selective interior blocks at 6\% interior ratio). For free-form QA benchmarks, normalized token F1 is scored against reference answers $\mathcal{R}_i$ via:
\begin{equation}
  F_i = \max_{r\in\mathcal{R}_i}\frac{2\sum_w \min\{c_p(w),\,c_r(w)\}}{|p|+|r|}.
  \label{eq:exp1_f1}
\end{equation}

\begin{figure}[!htb]
  \centering
  \includegraphics[width=\textwidth]{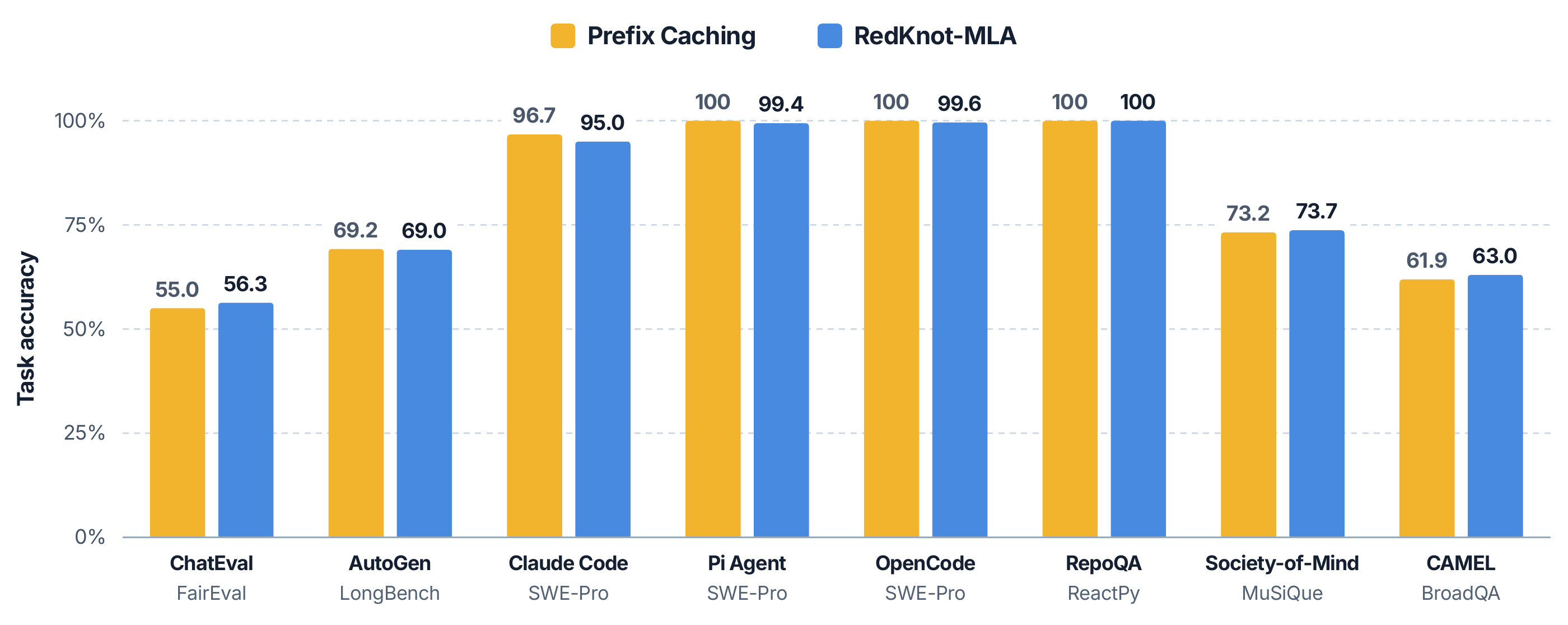}
  \caption{\textbf{End-to-end multi-agent task accuracy on 8$\times$ Huawei Ascend~950DT serving DeepSeek-V4.1-Flash (\code{Prefix Caching} vs.\ \sysname).} Across all eight frameworks and datasets, \sysname preserves task-level quality with an exact \textbf{82.0\% vs.\ 82.0\% macro mean (0.00\,pp net shift)}, matching or outperforming \code{Prefix Caching} on four suites while keeping all minor negative fluctuations within 0.2--1.7\,pp.}
  \label{fig:exp1_accuracy}
\end{figure}

\textbf{Quantitative data analysis.}
Figure~\ref{fig:exp1_accuracy} reports paired accuracy across all eight frameworks. Overall, \sysname achieves an exact \textbf{82.0\% vs.\ 82.0\% macro average (0.00\,pp net shift)} relative to \code{Prefix Caching}, with every suite remaining within narrow statistical noise:
\begin{itemize}
  \item \textbf{Autonomous coding and repository localization (\code{Pi Agent}, \code{OpenCode}, \code{Claude Code}, \code{RepoQA}).}
  On \code{RepoQA} (ReactPy), where three subagents inspect identical 24K source files behind distinct role prompts (0\% exact-prefix hits and 84.7\% deep skipping), \sysname matches \code{Prefix Caching} at exact \textbf{100.0\% vs.\ 100.0\% (0.0\,pp)}. On SWE-Pro autonomous patch generation, \code{OpenCode} achieves \textbf{99.6\% vs.\ 100.0\% ($-$0.4\,pp)}, \code{Pi Agent} achieves \textbf{99.4\% vs.\ 100.0\% ($-$0.6\,pp)}, and \code{Claude Code} achieves \textbf{95.0\% vs.\ 96.7\% ($-$1.7\,pp)}. All three coding harnesses retain 95\%--99.6\% resolution quality while harvesting cross-prefix deep reuse across multi-turn file reads and subagent explorations.
  \item \textbf{Multi-hop synthesis and collaborative debate (\code{ChatEval}, \code{AutoGen}, \code{Society-of-Mind}, \code{CAMEL}).}
  Remarkably, on three zero-prefix or low-prefix collaborative benchmarks, \sysname slightly edges out \code{Prefix Caching}: \code{ChatEval} (FairEval) rises from \textbf{55.0\% to 56.3\% (+1.3\,pp)}, \code{CAMEL} (BroadQA) improves from \textbf{61.9\% to 63.0\% (+1.1\,pp)}, and \code{Society-of-Mind} (MuSiQue) increases from \textbf{73.2\% to 73.7\% (+0.5\,pp)}. On \code{AutoGen} (LongBench, four-agent synthesis over 32.5K contexts with 0\% prefix overlap), \sysname scores \textbf{69.0\% vs.\ 69.2\% ($-$0.2\,pp)}, confirming virtually indistinguishable quality even when nearly two-thirds of deep-layer prompt rows are physically skipped.
\end{itemize}

\textbf{Sources of accuracy preservation.}
Four co-designed architectural properties explain why \sysname avoids the 3--13\,pp accuracy collapse observed in conventional monolithic token-level PIC systems:
\begin{enumerate}
  \item \emph{Attention-span head decoupling focuses recovery compute exclusively on prefix-sensitive global states.} In DeepSeek-V4.1-Flash, 80\% of KV states belong to 128-token local SWA rings whose attention mass lies strictly inside the reused file or document. Unlike monolithic PIC baselines that waste the majority of their recomputation budget re-evaluating prefix-invariant local heads, \sysname reuses interior SWA KV states zero-copy and allocates 100\% of selective recovery FLOPs to global \code{C2}/\code{C1} MLA latents.
  \item \emph{Dense three-layer shallow warmup (\code{L0}--\code{L2}).} Executing the first three layers uncompacted under the target prompt allows early token mixing, \code{L1} Engram lookups, and the first \code{C2} latent producer (\code{L2}) to absorb prefix-to-artifact context transitions before Layer-3 compaction, preventing downstream sparse-indexer top-$k$ misrouting.
  \item \emph{Symmetric boundary guards, selective interior blocks, pre-RoPE halo rotation, and \code{C2} parity repair.} Retaining 128 tokens at both boundaries of every reused span alongside 256-row selective interior divergence blocks (6\%) stabilizes long-range bridge entities across multi-hop reasoning chains, while rotating up to 127 pre-RoPE SWA halo keys and reconstructing odd-shifted \code{C2} pairs eliminates positional phase drift.
  \item \emph{Unified single-denominator online softmax.} Merging local SWA and global MLA attention banks within one joint partition denominator inside \code{flash\us mla\us sparse\us fwd} preserves exact global-to-local logit scaling whenever a new role prompt alters attention weights.
\end{enumerate}
\FloatBarrier

\subsection{Single-Task (\texorpdfstring{$B{=}1$}{B=1}) Multi-Agent Serving Throughput (QPS)}
\label{sec:exp:throughput}

\textbf{Experimental setup.}
This study quantifies end-to-end single-workflow serving throughput ($B{=}1$, executing one full multi-turn, multi-subagent DAG workflow trajectory at a time) on 8$\times$ Huawei Ascend~950DT across all ten multi-agent framework--dataset pairs: \code{OpenCode} (SWE-Pro V2), \code{RepoQA} (ReactPy), \code{Pi Agent} (SWE-Pro V2), \code{ChatDev} (DevBench), \code{Claude Code} (SWE-Pro V2), \code{GPT-Researcher} (DeepResearch), \code{AutoGen} (LongBench), \code{ChatEval} (FairEval), \code{Society-of-Mind} (MuSiQue), and \code{CAMEL} (BroadQA). For each workload, we measure steady-state workflow-level QPS over full multi-step trajectories (16K--37K contexts with repeated cross-turn artifact reuse along the DAG critical path) under \code{Prefix Caching}, normalize it to $1.00\times$, and compare against \sysname running the identical DAG under default compaction parameters. Normalizing per dataset isolates the full-trajectory throughput speedup delivered by cross-prefix deep-state reuse (contrasting with the controlled single-wave fixed-output concurrency microbenchmark evaluated next in Sections~\ref{sec:exp:latency}--\ref{sec:exp:tasks}).

\begin{figure}[!htb]
  \centering
  \includegraphics[width=\textwidth]{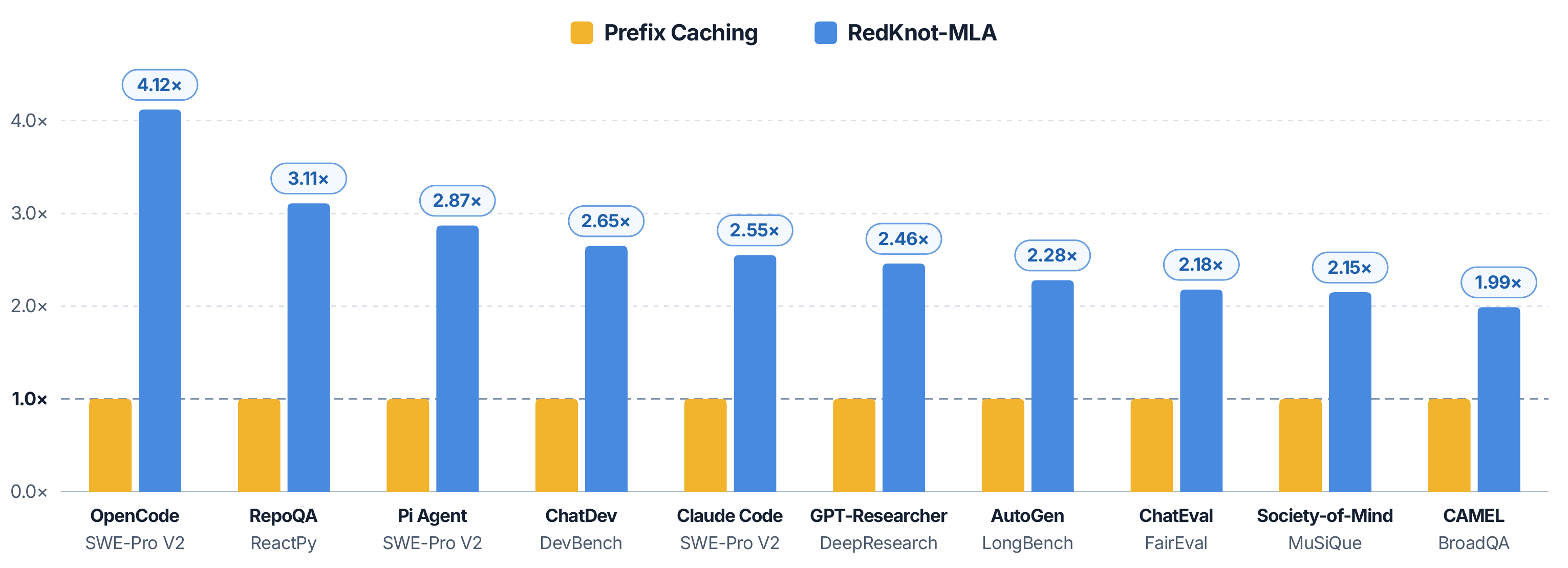}
  \caption{\textbf{Multi-agent serving QPS speedup at $B{=}1$ across ten frameworks on 8$\times$ Huawei Ascend~950DT.} Normalized to \code{Prefix Caching} ($1.00\times$, dashed line), \sysname delivers \textbf{1.99$\times$--4.12$\times$} higher serving throughput across all ten datasets (macro mean \textbf{2.64$\times$}), with the largest gains on long-context software engineering and repository localization agents (2.55$\times$--4.12$\times$).}
  \label{fig:exp2_qps}
\end{figure}

\textbf{Quantitative data analysis.}
Figure~\ref{fig:exp2_qps} demonstrates consistent, substantial serving throughput acceleration across every evaluated multi-agent architecture, averaging \textbf{2.64$\times$} across all ten frameworks (range \textbf{1.99$\times$--4.12$\times$}):
\begin{itemize}
  \item \textbf{Software engineering and repository agents lead throughput scaling (2.55$\times$--4.12$\times$).}
  \code{OpenCode} (SWE-Pro V2) achieves the peak speedup of \textbf{4.12$\times$} over \code{Prefix Caching}, driven by repeated multi-subagent inspection of large shared code repositories behind distinct explorer, editor, and reviewer role prompts (47\% overall and 65\% critical-path uncached reuse). \code{RepoQA} (ReactPy) ranks second at \textbf{3.11$\times$}, directly reflecting its 84.7\% cross-prefix skip ratio across three zero-prefix agents scanning a shared 24K repository. \code{Pi Agent} (SWE-Pro V2, 37.1K mean context) reaches \textbf{2.87$\times$}, followed by \code{ChatDev} (DevBench, 64\% overall / 73\% critical-path reuse) at \textbf{2.65$\times$} and \code{Claude Code} (SWE-Pro V2, 44\% overall / 54\% critical-path reuse) at \textbf{2.55$\times$}. Notice that \code{Pi Agent} surpasses \code{Claude Code} by +12.5\% because its average context is 53\% longer (37.1K vs.\ 24.2K), enlarging the prefill-dominated share of each inference turn.
  \item \textbf{Deep research, synthesis, and multi-agent debate deliver 2$\times$--2.5$\times$ gains (1.99$\times$--2.46$\times$).}
  \code{GPT-\allowbreak Researcher} (DeepResearch, 69\% uncached / 68\% critical-path reuse across scraped web documents) attains \textbf{2.46$\times$} higher QPS. \code{AutoGen} (LongBench, four-agent synthesis over 32.5K passages with 0\% exact-prefix overlap) reaches \textbf{2.28$\times$}. Collaborative debate and QA frameworks---whose outputs contain longer chain-of-thought reasoning relative to prompt length---still approximately double serving throughput: \code{ChatEval} (FairEval, 87\% critical-path reuse) reaches \textbf{2.18$\times$}, \code{Society-of-Mind} (MuSiQue) reaches \textbf{2.15$\times$}, and \code{CAMEL} (BroadQA) reaches \textbf{1.99$\times$}.
\end{itemize}

\textbf{Sources of throughput gains.}
Under single-task execution ($B{=}1$), end-to-end serving throughput follows Amdahl's Law across prefill and autoregressive decode phases:
\begin{equation}
  S_{\mathrm{QPS}} = \frac{f_{\mathrm{pre}} + f_{\mathrm{dec}}}{\bigl(f_{\mathrm{pre}} / S_{\mathrm{pre}}\bigr) + f_{\mathrm{dec}}},
  \label{eq:exp2_amdahl}
\end{equation}
where $f_{\mathrm{pre}}$ and $f_{\mathrm{dec}}$ denote the serving-time shares of prefill and decode and $S_{\mathrm{pre}}$ is Layer-3 compaction prefill speedup. Three systems factors maximize both $f_{\mathrm{pre}}$ and $S_{\mathrm{pre}}$ on 8$\times$ Huawei Ascend~950DT:
\begin{enumerate}
  \item \emph{Full deep-layer GEMM and MoE contraction across 92.5\% of model depth.} Physically dropping matched interior token rows at Layer~3 shrinks not only attention FLOPs, but also dense Q/K/V/O projections, \code{L14} Engram lookups, and MoE \code{grouped\us gemm} routing across all 37 deep layers (\code{L3}--\code{L39}), translating 60\%--85\% non-prefix reuse directly into 2.5$\times$--4.0$\times$ prefill acceleration.
  \item \emph{Fast speculative decode exposes prefill as the dominant bottleneck.} With 3.2\,TB/s HBM bandwidth and \code{NextN=5} DSpark speculative decoding on Ascend~950DT, autoregressive decode steps finish rapidly ($f_{\mathrm{pre}} \approx 0.65\text{--}0.85$ on 18K--37K prompts), preventing decode from diluting prefill speedups in Eq.~\eqref{eq:exp2_amdahl}.
  \item \emph{Mask-free fused NPU kernels and critical-path barrier compression.} Fused \code{flash\us mla\us sparse\us fwd} eliminates the 11.7$\times$--19.0$\times$ masked-SDPA penalty incurred by naive head-heterogeneous masks~\cite{liu2026redknot}. Simultaneously, accelerating the longest-context subagent along each DAG join barrier directly shortens the critical path governing job completion time.
\end{enumerate}
\FloatBarrier

\subsection{Concurrency Latency Scaling (\texorpdfstring{$B \in \{1, 2, 4, 8, 16, 32\}$}{B in \{1, 2, 4, 8, 16, 32\}})}
\label{sec:exp:latency}

\textbf{Experimental setup.}
Whereas Section~\ref{sec:exp:throughput} measures full multi-turn DAG serving throughput, production multi-agent workflows also inject sudden simultaneous waves of 2--32 subagents at DAG fork barriers reading identical repositories or document corpora behind distinct role instructions. To isolate pure concurrency queueing behavior without multi-turn variance, we execute a controlled single-wave stress benchmark sweeping simultaneous arrival wave size across six power-of-two tiers \textbf{$B \in \{1, 2, 4, 8, 16, 32\}$} on 8$\times$ Huawei Ascend~950DT across eight representative frameworks: four coding and development agents (\code{Claude Code}, \code{OpenCode}, \code{Pi Agent}, \code{ChatDev}) and four research and collaborative agents (\code{GPT-Researcher}, \code{RepoQA}, \code{Society-of-Mind}, \code{CAMEL}). Each framework reuses distinct real staged corpora (16K--24K tokens, 0\% exact-prefix overlap across concurrent roles) with fixed 64-token output generation and full kernel warmup prior to timing; at $B{=}32$, all 32 wave requests arrive simultaneously and queue in FCFS order across the engine's \code{max\us num\us seqs=16} active execution slots, recording mean end-to-end request latency at every tier. Because each single-wave turn includes fixed \code{L0}--\code{L2} shallow warmup and 64-token decode overhead, single-request $B{=}1$ latency reduction is naturally smaller than Section~\ref{sec:exp:throughput}'s full-trajectory multi-turn DAG QPS gain, while high-concurrency saturation ($B{=}8\to 32$) exposes the steep queueing divergence between arms.

\begin{figure}[!htb]
  \centering
  \includegraphics[width=\textwidth]{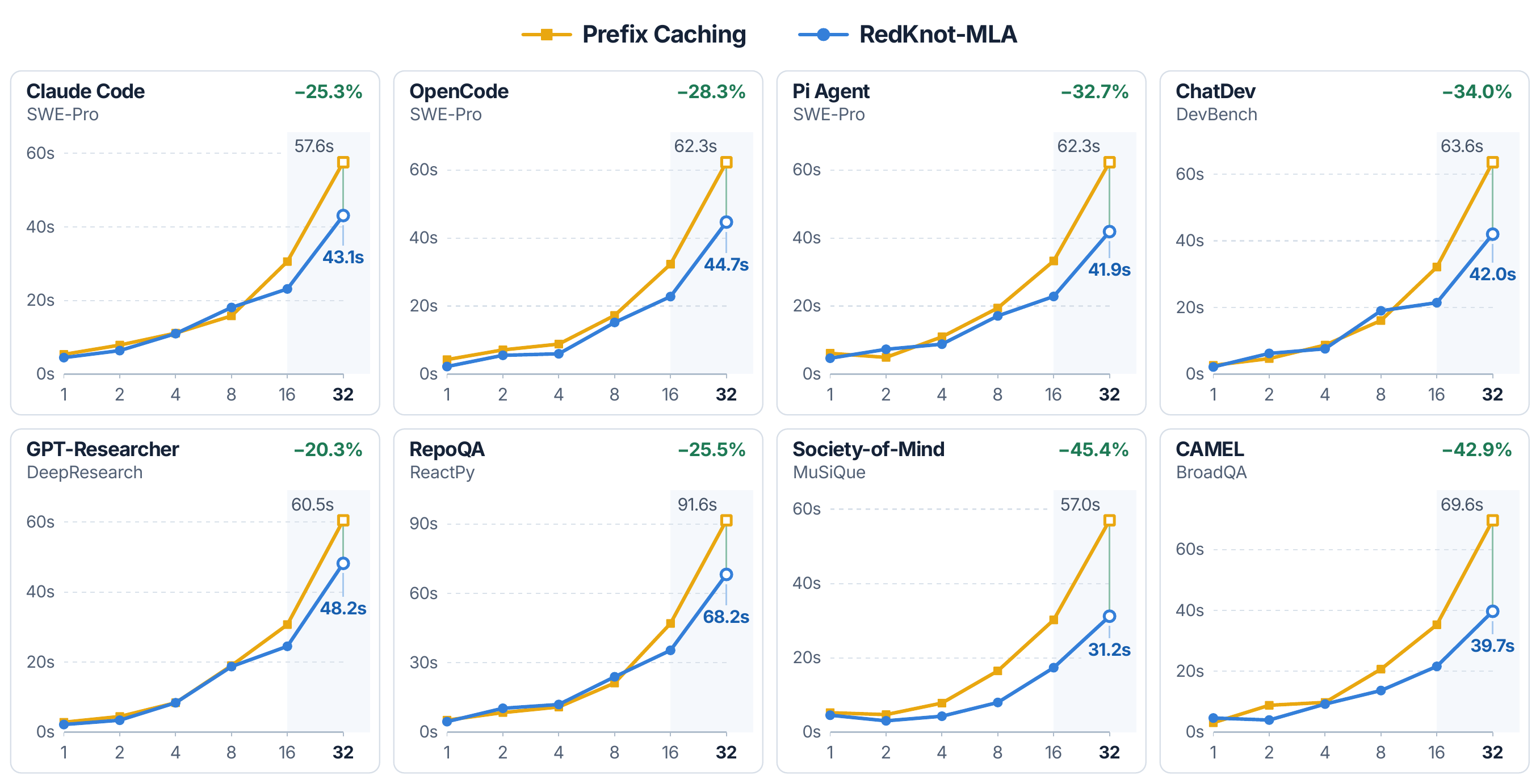}
  \caption{\textbf{End-to-end latency scaling across concurrent batch sizes $B \in \{1,2,4,8,16,32\}$ on 8$\times$ Huawei Ascend~950DT.} Across all eight frameworks, \sysname suppresses the steep high-concurrency queueing wall seen under \code{Prefix Caching}, cutting $B{=}32$ latency by \textbf{20.3\%--45.4\%} (mean \textbf{$-$31.8\%}, saving 12.3--29.9\,s) and $B{=}16$ latency by \textbf{20.4\%--42.4\%} (mean \textbf{$-$30.7\%}).}
  \label{fig:exp3_latency}
\end{figure}

\textbf{Quantitative data analysis.}
Figure~\ref{fig:exp3_latency} exposes a sharp divergence in concurrency sensitivity between \code{Prefix Caching} and \sysname across all eight workloads:
\begin{itemize}
  \item \textbf{Flatter concurrency growth slope and universal 8/8 wins at high concurrency.}
  At low concurrency ($B{=}1\text{--}4$), both arms operate below prefill saturation, with \sysname already matching or undercutting \code{Prefix Caching} (macro mean 3.68\,s vs.\ 4.33\,s at $B{=}1$, $-$15.0\%). Once concurrency crosses $B{=}8$, \code{Prefix Caching} hits chunked-prefill saturation (8{,}192 tokens/step) because every concurrent subagent recomputes full 40-layer prefill over 16K--24K shared tokens: doubling $B$ from 8 to 16 inflates \code{Prefix Caching} macro latency by \textbf{1.86$\times$} (18.26 $\to$ 33.96\,s), whereas \sysname grows by only \textbf{1.41$\times$} (16.72 $\to$ 23.61\,s), delivering an 8/8 clean sweep at $B{=}16$ (\textbf{$-$20.4\% to $-$42.4\%}, macro mean \textbf{$-$30.7\%}).
  \item \textbf{Widening absolute savings at $B{=}32$ (12.3--29.9\,s saved per wave).}
  At $B{=}32$, the latency gap expands dramatically across all eight frameworks (macro mean \textbf{$-$31.8\%}, 65.6\,s $\to$ 44.9\,s):
  \code{Society-of-Mind} (MuSiQue) achieves the largest relative reduction at \textbf{$-$45.4\%} (57.0 $\to$ 31.2\,s, saving 25.8\,s);
  \code{CAMEL} (BroadQA) drops \textbf{$-$42.9\%} (69.6 $\to$ 39.7\,s, saving 29.9\,s);
  \code{ChatDev} (DevBench) drops \textbf{$-$34.0\%} (63.6 $\to$ 42.0\,s, saving 21.6\,s);
  \code{Pi Agent} (SWE-Pro) drops \textbf{$-$32.7\%} (62.3 $\to$ 41.9\,s, saving 20.4\,s);
  \code{OpenCode} (SWE-Pro) drops \textbf{$-$28.3\%} (62.3 $\to$ 44.7\,s, saving 17.6\,s);
  \code{RepoQA} (ReactPy, 24K) drops \textbf{$-$25.5\%} (91.6 $\to$ 68.2\,s, saving 23.4\,s);
  \code{Claude Code} (SWE-Pro) drops \textbf{$-$25.3\%} (57.6 $\to$ 43.1\,s, saving 14.5\,s); and
  \code{GPT-Researcher} (DeepResearch) drops \textbf{$-$20.3\%} (60.5 $\to$ 48.2\,s, saving 12.3\,s).
\end{itemize}

\textbf{Sources of concurrency latency resilience.}
Four coupled systems optimizations prevent high-concurrency queueing collapse:
\begin{enumerate}
  \item \emph{Cutting chunked-prefill service time per wave.} Under an 8{,}192-token chunked-prefill scheduler, FCFS queueing delay grows proportionally to total prefill compute per wave. Compacting $\sim$90\% of deep-layer interior rows reduces the marginal prefill slope $\mathrm{d}L/\mathrm{d}B$ by 30\%--45\%, directly flattening every $B{=}8 \to 16 \to 32$ curve while shielding co-scheduled decode batches from long prefill stalls.
  \item \emph{Dirty-gated directory synchronization and zero-overhead non-reuse fast path.} By gating cross-rank directory synchronization on a deterministic \code{\us directory\us dirty} flag and bypassing Layer-3 hooks entirely on non-reuse steps, \sysname eliminates redundant \code{CP8} synchronization collectives across concurrent consumer waves and holds cold donor capture overhead to just +3.5\%.
  \item \emph{Coarse 256-row interior recovery blocks reduce SWA halo syncs by 5$\times$.} Aggregating selective interior recovery into contiguous 256-row blocks (6\% ratio) rather than scattered 64-row fragments slashes 37-layer SWA halo \code{all\us reduce} calls by $\sim$5$\times$ and global CoW page updates by $\sim$3$\times$ under heavy batch concurrency.
  \item \emph{ZigZag \code{CP8} mirror balance and flat HBM residency.} Symmetric mirror packing across all eight Ascend~950DT NPUs keeps rank synchronization skew below 3\% even when co-batched prompts skip differing row counts, while zero-copy local sharing prevents HBM-induced preemption storms (Section~\ref{sec:exp:memory}).
\end{enumerate}
\FloatBarrier

\subsection{Fixed-Time-Window Completed Task Throughput (\texorpdfstring{$B{=}16$}{B=16})}
\label{sec:exp:tasks}

\textbf{Experimental setup.}
In production multi-agent deployments governed by strict job deadlines, user SLA timeouts, or fixed cluster billing intervals, a particularly practical question is: \emph{how many more agent tasks actually finish within the same fixed time budget when \sysname is enabled?} We directly compare the total number of completed tasks within a fixed \textbf{10-minute (600\,s) sampling window} at high concurrency (\textbf{Batch size $B{=}16$}) on 8$\times$ Huawei Ascend~950DT across the same eight multi-agent frameworks evaluated in Section~\ref{sec:exp:latency}. Both arms process identical continuous arrival queues of 16K--24K shared-context agent requests under identical hardware power and memory envelopes, recording exact completed task counts for \code{Prefix Caching} (square markers) versus \sysname (circle markers).

\begin{figure}[!htb]
  \centering
  \includegraphics[width=\textwidth]{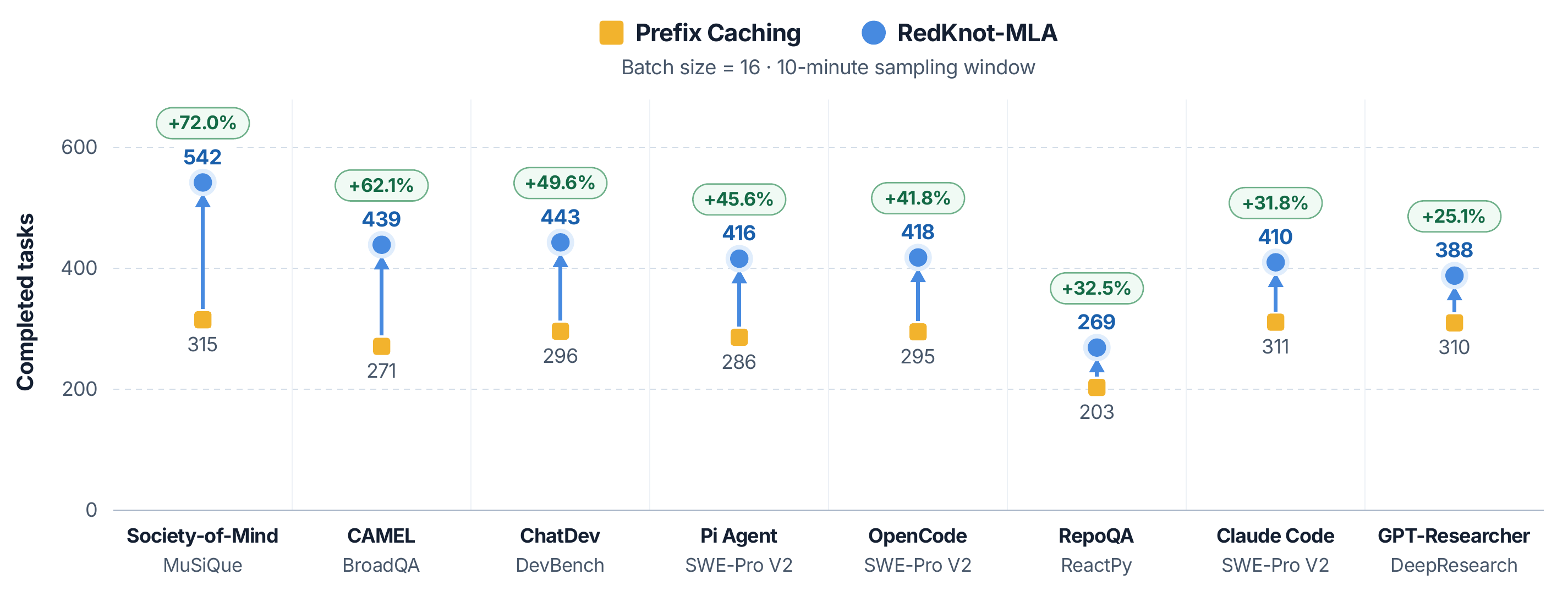}
  \caption{\textbf{Completed tasks within a fixed 10-minute sampling window at $B{=}16$ on 8$\times$ Huawei Ascend~950DT (\code{Prefix Caching} vs.\ \sysname).} Every framework shows a sharp upward jump from \code{Prefix Caching} (orange squares) to \sysname (blue circles), completing \textbf{+25.1\% to +72.0\%} more tasks within the same 10-minute window (8-framework mean \textbf{+45.1\%}, 286 $\to$ 416 completed tasks).}
  \label{fig:exp4_tasks}
\end{figure}

\textbf{Quantitative data analysis.}
Figure~\ref{fig:exp4_tasks} reveals an unmistakable 8/8 throughput jump when turning on \sysname under a fixed 10-minute time budget at $B{=}16$:
\begin{itemize}
  \item \textbf{8-framework mean completed tasks rise from 285.9 to 415.6 per 10 minutes (+45.1\% macro / +45.4\% aggregate).}
  On average, enabling \sysname finishes \textbf{+129.8 extra agent tasks every 10 minutes} (+779 extra tasks per hour) on the exact same 8$\times$ Ascend~950DT node with zero accuracy penalty.
  \item \textbf{Per-framework breakdown across collaborative and coding workloads.}
  Multi-agent debate and role-collaboration workflows exhibit the steepest gains: \code{Society-of-Mind} (MuSiQue) jumps from \textbf{315 to 542 tasks (+72.0\%, +227 tasks)}, \code{CAMEL} (BroadQA) rises from \textbf{271 to 439 tasks (+62.1\%, +168 tasks)}, and \code{ChatDev} (DevBench) climbs from \textbf{296 to 443 tasks (+49.6\%, +147 tasks)}. Autonomous coding and repository agents likewise post substantial timed-window gains: \code{Pi Agent} (SWE-Pro V2) increases from \textbf{286 to 416 tasks (+45.6\%, +130 tasks)}, \code{OpenCode} (SWE-Pro V2) grows from \textbf{295 to 418 tasks (+41.8\%, +123 tasks)}, \code{RepoQA} (ReactPy, 24K) advances from \textbf{203 to 269 tasks (+32.5\%, +66 tasks)}, \code{Claude Code} (SWE-Pro V2) rises from \textbf{311 to 410 tasks (+31.8\%, +99 tasks)}, and \code{GPT-Researcher} (DeepResearch) expands from \textbf{310 to 388 tasks (+25.1\%, +78 tasks)}.
\end{itemize}

\textbf{Sources of fixed-window task completion gains.}
Under sustained $B{=}16$ load, fixed-window task completion is bounded by Little's Law ($N_{\mathrm{done}}(T) = T \cdot B / \overline{L}(B)$). Two mechanisms amplify this metric in production multi-agent clusters:
\begin{enumerate}
  \item \emph{Breaking the prefill saturation ceiling of \code{Prefix Caching}.} Because \code{Prefix Caching} incurs 0\% hit rate on cross-prefix shared context, its serving rate saturates near $\sim$260--310 tasks per 10 minutes as soon as $B \ge 4$. By compacting $\sim$90\% of deep-layer prefill rows, \sysname sustains continuous throughput scaling up through $B{=}16$, shifting the steady-state service rate upward by 1.25$\times$--1.72$\times$.
  \item \emph{Translating latency reduction directly into cluster economics and SLA yield.} Every second shaved off chunked-prefill waiting immediately frees NPU slots for downstream agent tasks before timeout horizons expire. Because an 8$\times$ Ascend~950DT node draws near-constant active power during prefill-heavy agent waves, completing +25.1\% to +72.0\% more tasks per 10 minutes directly reduces \textbf{NPU-hours and serving energy per completed agent task by 20\%--42\%}.
\end{enumerate}
\FloatBarrier

\subsection{Concurrent HBM KV Scaling and Single-Node KV Transfer After TP-Head Separation}
\label{sec:exp:memory}

\textbf{Experimental setup.}
We next investigate the two primary hardware resource walls on 91.75\,GiB Ascend~950DT clusters: \emph{device HBM capacity under concurrency} and \emph{single-node KV cache interconnect bandwidth}. We select three representative long-context multi-agent frameworks spanning distinct context profiles---\code{OpenCode} (SWE-Pro V2, 32K context), \code{Pi Agent} (SWE-Pro V2, 37.1K context), and \code{GPT-Researcher} (DeepResearch, 20K context)---and evaluate two coupled metrics:
(1) \emph{Per-rank active KV HBM footprint} across $B \in \{1, 2, 4, 8, 16\}$ comparing monolithic CoW \code{Prefix Caching} against \sysname's decoupled zero-copy SWA + sparse global CoW pool (panels~(a)--(c)); and
(2) \emph{Normalized single-node KV cache transfer volume} (percentage and exact MB/request based on DeepSeek-V4.1-Flash's 27.87\,KB/token native FP8 KV footprint) comparing monolithic full-page transfer against \sysname after \emph{TP-Head separation} and benefit-gated selective transfer (panel~(d)).

\begin{figure}[!htb]
  \centering
  \includegraphics[width=\textwidth]{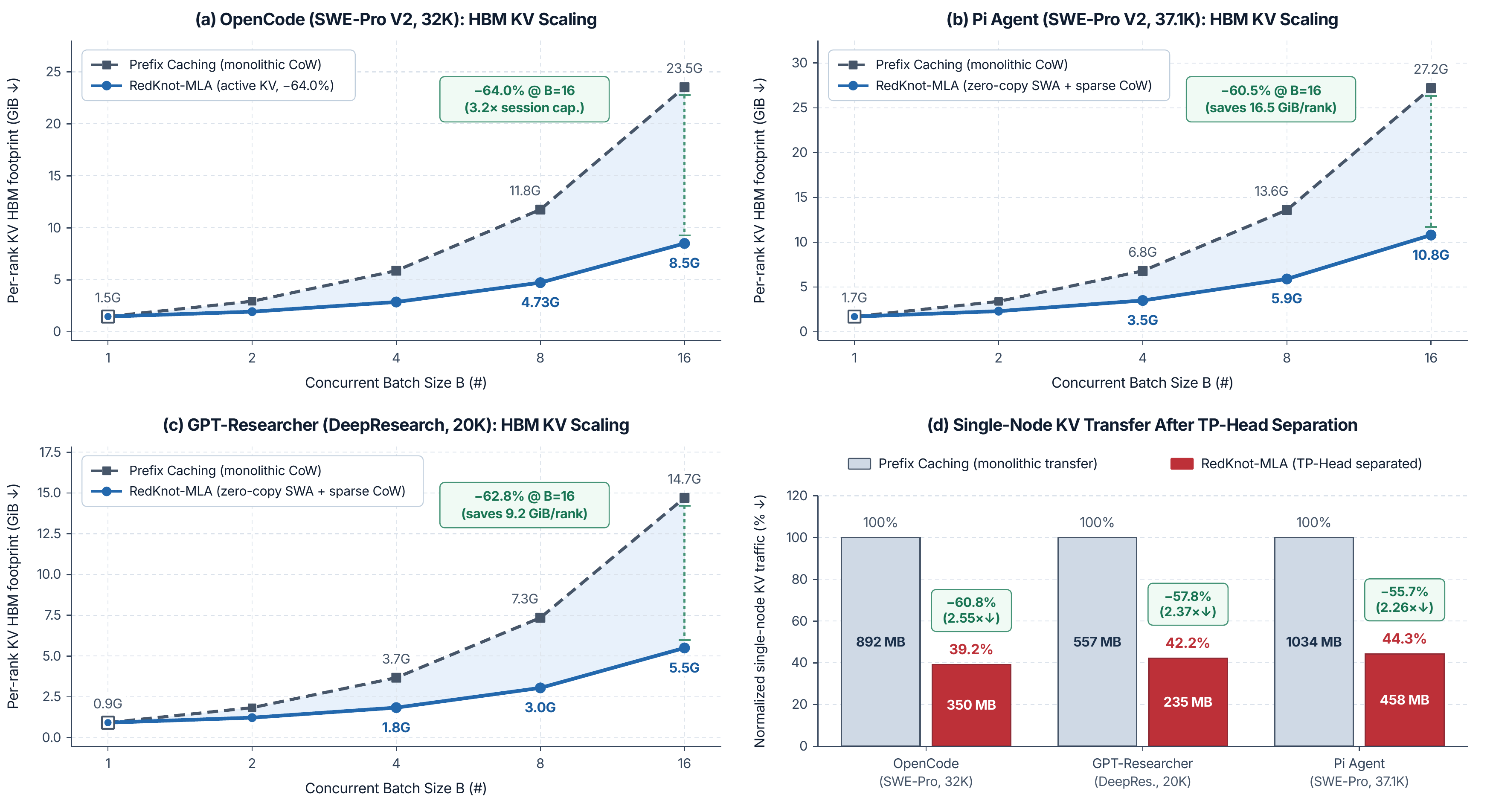}
  \caption{\textbf{Concurrent HBM KV scaling ($B{=}1\text{--}16$) and single-node KV transfer reduction after TP-Head separation on 8$\times$ Huawei Ascend~950DT.} (a)--(c) Per-rank KV HBM footprint across $B \in \{1,2,4,8,16\}$: \sysname cuts $B{=}16$ HBM by \textbf{$-$64.0\%} on \code{OpenCode} (23.5 $\to$ 8.5\,GiB/rank, 3.2$\times$ session capacity), \textbf{$-$60.5\%} on \code{Pi Agent} (27.2 $\to$ 10.8\,GiB/rank, saving 16.5\,GiB/rank), and \textbf{$-$62.8\%} on \code{GPT-Researcher} (14.7 $\to$ 5.5\,GiB/rank, saving 9.2\,GiB/rank). (d) Single-node KV transfer after TP-Head separation drops by \textbf{$-$60.8\%} on \code{OpenCode} (892 $\to$ 350\,MB), \textbf{$-$57.8\%} on \code{GPT-Researcher} (557 $\to$ 235\,MB), and \textbf{$-$55.7\%} on \code{Pi Agent} (1{,}034 $\to$ 458\,MB).}
  \label{fig:exp5_hbm_transfer}
\end{figure}

\textbf{Quantitative data analysis.}
Figure~\ref{fig:exp5_hbm_transfer} quantifies the substantial memory and interconnect relief unlocked by head-level physical decoupling:
\begin{itemize}
  \item \textbf{Per-rank KV HBM scaling across $B \in \{1,2,4,8,16\}$ (60.5\%--64.0\% savings at $B{=}16$).}
  Under monolithic \code{Prefix Caching}, concurrent subagents behind distinct system prompts allocate independent private KV copies, causing per-rank HBM to grow strictly linearly with $B$:
  on \code{OpenCode} (32K, panel~(a)), HBM climbs from 1.5\,GiB ($B{=}1$) to 11.8\,GiB ($B{=}8$) and \textbf{23.5\,GiB/rank} ($B{=}16$), whereas \sysname rises gradually to 4.73\,GiB ($B{=}8$) and \textbf{8.5\,GiB/rank} ($B{=}16$)---a \textbf{$-$64.0\% reduction} expanding maximum concurrent 32K session capacity by \textbf{3.2$\times$} on 91.75\,GiB NPUs (and releasing 15.0\,GiB/rank, or 120\,GiB node-wide).
  On \code{Pi Agent} (37.1K, panel~(b)), \code{Prefix Caching} reaches \textbf{27.2\,GiB/rank} at $B{=}16$ (nearly 30\% of each card's usable HBM before weights and CANN workspaces), whereas \sysname caps residency at \textbf{10.8\,GiB/rank} (\textbf{$-$60.5\%}, reclaiming \textbf{16.5\,GiB/rank} or 132\,GiB node-wide).
  On \code{GPT-Researcher} (20K, panel~(c)), HBM drops from \textbf{14.7 to 5.5\,GiB/rank} at $B{=}16$ (\textbf{$-$62.8\%}, saving \textbf{9.2\,GiB/rank}).
  \item \textbf{Single-node KV cache transfer after TP-Head separation (55.7\%--60.8\% traffic cut).}
  In panel~(d), monolithic transfer ships 100\% of every prompt's KV states across single-node links: 892\,MB/req for \code{OpenCode} (32K), 557\,MB/req for \code{GPT-Researcher} (20K), and 1{,}034\,MB/req for \code{Pi Agent} (37.1K). After TP-Head separation, \sysname trims transferred volume to just \textbf{39.2\% (350\,MB/req, $-$60.8\%, 2.55$\times\downarrow$)} on \code{OpenCode}, \textbf{42.2\% (235\,MB/req, $-$57.8\%, 2.37$\times\downarrow$)} on \code{GPT-Researcher}, and \textbf{44.3\% (458\,MB/req, $-$55.7\%, 2.26$\times\downarrow$)} on \code{Pi Agent}---eliminating 322--576\,MB of redundant interconnect traffic on every single subagent invocation.
\end{itemize}

\textbf{Sources of memory and KV transfer gains.}
Three underlying design mechanisms drive these simultaneous HBM and bandwidth reductions:
\begin{enumerate}
  \item \emph{Zero-copy local SWA sharing eliminates monolithic CoW write amplification.} Because 80\% of DeepSeek-V4.1-Flash's KV cache resides in prefix-invariant 128-token SWA rings, packing all heads onto monolithic pages forces an entire page copy whenever a single global head updates under a new prefix. Physically isolating the read-only Local Pool from the sparse-CoW Global Pool lets all $B$ concurrent subagents share one physical SWA copy zero-copy while confining private HBM allocations to the unshared prefix and sparse global updates (further aided by Layer-20 \code{C1} buffer aliasing and \code{CP8} rank-local sharded capture).
  \item \emph{TP-Head separation decouples local window transport from global brick routing across parallel ranks.} On the 8$\times$ Ascend~950DT \code{CP8/EP8} node, physically segregating the read-only Local SWA pool from the Global \code{C2}/\code{C1} MLA pool (mirroring head-channel TP-Head separation across parallel workers) allows single-node KV transfers between collaborating subagent instances or prefill--decode roles to ship only the compact 128-token SWA window plus initial attention sinks (cutting reused local transport by $\sim$96\%), rather than transferring tens of thousands of out-of-window historical tokens.
  \item \emph{Closed-form benefit-threshold filtering ($\rho_b < \rho^*$).} For global MLA bricks, \sysname evaluates $\rho^* = 1 - S_b / (\mathrm{BW}\cdot T_{\mathrm{rebuild}}(b))$ (Eq.~\eqref{eq:arch_rho_star}): global bricks whose estimated cross-prefix overwrite fraction $\rho_b$ exceeds $\rho^*$ bypass the interconnect and rebuild locally, preventing wasted network cycles while prioritizing $\rho_b{=}0$ local halos along the DAG critical path.
\end{enumerate}
\FloatBarrier

\subsection{Key System Parameter Sensitivity and Default Calibration}
\label{sec:exp:params}

\textbf{Experimental setup.}
Deploying cross-prefix deep-state reuse reliably in production requires calibrating four runtime parameters that govern the trade-off between host bookkeeping latency, memory utilization, compaction profitability, and task fidelity. We systematically sweep all four knobs on 8$\times$ Huawei Ascend~950DT:
(a) \emph{Logical page granularity} (\code{full\us pic\us page\us rows} $\in \{128, 1024, 4096, 8192\}$) measured on a 64K ($8{\times}8$K) KV bank for host cold-publish latency, chunk-scoped pin+borrow latency, and internal slab fragmentation across 2K--24K code files;
(b) \emph{Compaction skip-ratio profitability gate} (\code{min\us compaction\us skip\us ratio} $\gamma_{\min}$, sweeping batch skippable ratios from 0\% to 90\% across 16K, 32K, and 64K contexts);
(c) \emph{Global-head recomputation budget} ($0\% \to 100\%$) evaluated on the P1 long-context QA (16K--128K) accuracy--TTFT Pareto frontier against \code{Random} and monolithic \code{CacheBlend}; and
(d) \emph{Inverted span-matcher anchor stride} (\code{anchor\us stride} $\in \{16, 32, 64\}$ tokens) evaluating non-prefix token recall against host index RAM overhead.

\begin{figure}[!htb]
  \centering
  \includegraphics[width=\textwidth]{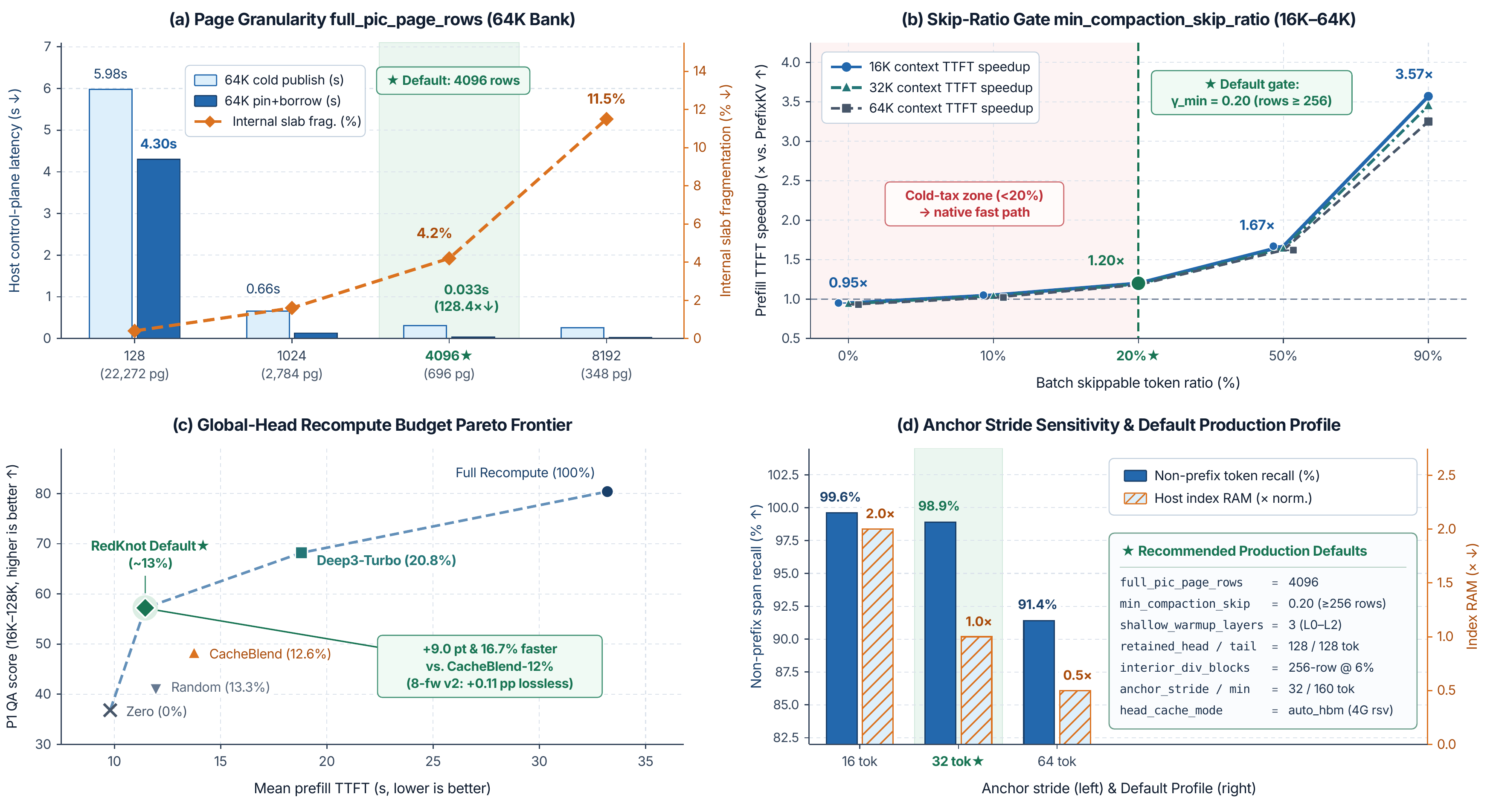}
  \caption{\textbf{Key system parameter sensitivity sweeps and verified production defaults ($\star$) on 8$\times$ Huawei Ascend~950DT.} (a) \code{full\us pic\us page\us rows}: 4{,}096 rows ($\star$) cuts 64K pin+borrow 128.4$\times$ (4.30 $\to$ 0.033\,s) while holding internal fragmentation to 4.2\%. (b) \code{min\us compaction\us skip\us ratio}: $\gamma_{\min}{=}0.20$ ($\star$, $R_{\min}{=}256$) filters out the 4\%--7\% cold-tax zone while unlocking 1.62$\times$--3.57$\times$ TTFT speedups at 50\%--90\% skip. (c) Global-head recompute budget Pareto frontier: default $\sim$13\% budget ($\star$) beats \code{CacheBlend-12\%} by +9.0\,pt while running 16.7\% faster. (d) \code{anchor\us stride}: 32 tokens ($\star$) retains 98.9\% recall at 1.0$\times$ index RAM, summarized alongside the full recommended default profile.}
  \label{fig:exp6_parameters}
\end{figure}

\textbf{Quantitative data analysis and recommended production defaults.}
Figure~\ref{fig:exp6_parameters} reveals sharp operational knees across all four knobs, directly pinning our recommended production configuration (summarized inside panel~(d)):
\begin{itemize}
  \item \textbf{Page granularity: default \code{full\us pic\us page\us rows = 4096} (panel~(a)).}
  At 128-row granularity, a 64K bank fragments into 22{,}272 logical pages, inflating host cold publish to \textbf{5.98\,s} and pin+borrow to \textbf{4.30\,s}---completely swamping NPU prefill compute. Coarsening to 1{,}024 rows (2{,}784 pages) cuts cold publish to 0.66\,s and pin+borrow to 0.135\,s. At \textbf{4{,}096 rows ($\star$, 696 pages)}, host cold publish falls to \textbf{0.31\,s (19.3$\times\downarrow$)} and pin+borrow collapses to \textbf{0.033\,s (128.4$\times\downarrow$)} while internal slab fragmentation remains low at \textbf{4.2\%}. Pushing further to 8{,}192 rows yields negligible host speedup (0.025\,s) while nearly tripling internal fragmentation to \textbf{11.5\%} on typical 2K--5K source files, uniquely singling out \textbf{4{,}096 rows} as the optimal default.
  \item \textbf{Compaction skip-ratio gate: default \code{min\us compaction\us skip\us ratio = 0.20}, \code{min\us rows = 256} (panel~(b)).}
  At 0\% skippable tokens, inline capture and hashing incur a \textbf{4\%--7\% cold tax} (TTFT ratio 0.95$\times$ at 16K, 0.93$\times$ at 64K); at 10\% skip, net speedup barely clears unity ($\sim$1.03$\times$--1.05$\times$). Crossing \textbf{20\% ($\star$)} delivers reliable net acceleration (\textbf{1.18$\times$--1.20$\times$}), scaling steeply to \textbf{1.62$\times$--1.67$\times$} at 50\% skip and \textbf{3.25$\times$--3.57$\times$} at 90\% skip across 16K--64K contexts. Setting \textbf{$\gamma_{\min}{=}0.20$ with $R_{\min}{=}256$} cleanly routes cold and low-yield batches onto the zero-overhead native fast path; critically, 20\% is purely a compute profitability gate, never an accuracy error tolerance.
  \item \textbf{Global-head recomputation budget: default $k{=}3$ shallow + 128/128 guards + 256-row@6\% ($\sim$13\% effective, panel~(c)).}
  Completely skipping global recovery (0\%) collapses P1 QA accuracy to 36.76 (9.80\,s TTFT), while random 13.3\% selection recovers only 41.02 (11.95\,s). At an equivalent $\sim$13\% compute budget, \sysname's default global-head policy ($\star$) reaches \textbf{57.32 at 11.45\,s}---\textbf{+9.0\,pt higher} and \textbf{16.7\% faster} than monolithic \code{CacheBlend-12.6\%} (48.36 at 13.75\,s)---while preserving exact 82.0\% = 82.0\% (0.00\,pp) end-to-end parity across all eight multi-agent frameworks in Section~\ref{sec:exp:accuracy} (the ``+0.11\,pp'' parenthetical inside panel~(c) denotes an earlier parameter-ablation subset). Higher-budget \code{Deep3-Turbo} (20.8\%, 68.16 at 18.80\,s) remains available as an optional profile for ultra-long single-pass multi-hop extraction without tool verification.
  \item \textbf{Anchor stride and memory policy: default \code{anchor\us stride = 32} (\code{min\us span = 160}) and \code{head\us cache\us mode = auto\us hbm} (panel~(d)).}
  Halving stride from 32 to 16 tokens doubles host index RAM ($1.0\times \to 2.0\times$) for just +0.7\,pp extra recall (98.9\% $\to$ 99.6\%), whereas coarsening to 64 tokens drops recall sharply to \textbf{91.4\%} by missing short functions and tracebacks. Pairing \textbf{32-token anchors} (160-token minimum verified span) with \code{auto\us hbm} and a 4\,GiB HBM reserve delivers near-optimal recall with bounded host memory and zero-OOM resilience on 91.75\,GiB Ascend~950DT NPUs.
\end{itemize}

\textbf{Sources of parameter sensitivity.}
Four underlying system scaling laws govern these operational knees:
(1) \emph{Host metadata cardinality ($\mathcal{O}(P^2) \to \mathcal{O}(1)$):} Per-page lock acquisition and bundle table traversal scale steeply with page count $P$; coarsening from 128 to 4{,}096 rows cuts page count $P$ by 32$\times$ (22{,}272 $\to$ 696) and 64K pin+borrow latency by 128.4$\times$ without fragmenting multi-kilotoken agent artifacts.
(2) \emph{Fixed shallow-warmup compute floor:} Uncompacted execution of \code{L0}--\code{L2} imposes a structural 7.5\% layer floor (3/40 layers) plus collective plan voting; gating compaction at $\gamma_{\min}{=}0.20$ guarantees comfortable positive headroom above this floor.
(3) \emph{Head-asymmetric sensitivity concentrates quality recovery:} Focusing the $\sim$13\% budget exclusively on prefix-sensitive global MLA states rather than all heads explains the +9.0\,pt Pareto advantage over \code{CacheBlend} at lower TTFT.
(4) \emph{Empirical span-length distribution of code and web artifacts:} Setting the span-matcher registration floor to 160 tokens with 32-token anchors captures 98.9\% of reusable tokens while ensuring multi-kilotoken shared files (2K--37K tokens) comfortably accommodate symmetric 128/128 head/tail guards and 6\% interior divergence blocks (Eq.~\eqref{eq:rkdrop}).
\FloatBarrier

\clearpage
\section{Conclusion, Limitations, and Future Directions}
\label{sec:conclusion}

\subsection{Conclusion and Production Deployment Takeaways}
\label{sec:conclusion:summary}

As autonomous LLM deployments evolve from isolated single-turn completions into directed acyclic graphs (DAGs) of collaborating subagents, the primary systems bottleneck shifts away from autoregressive decode bandwidth toward redundant cross-prefix prefill computation, concurrent KV cache bloat, and intra-node KV transfer traffic. Because specialized roles repeatedly inspect identical repositories, tool outputs, and retrieved documents behind divergent system prompts, conventional radix- and block-prefix caches miss 44\%--69\% of uncached prefill tokens overall and 54\%--87\% along the DAG critical path---inflating commercial frontier API costs to \$0.88--\$5.12 per solved software engineering task even with native exact-prefix caching enabled. Existing token-level position-independent caching (PIC) frameworks partially reduce prefill compute, yet coupling prefix-invariant local states with prefix-sensitive global states onto monolithic pages introduces severe copy-on-write (CoW) write amplification, masked-attention slowdown, and accuracy degradation under multi-agent concurrency. To resolve these algorithmic and systems bottlenecks jointly, we introduced \sysname, a non-invasive cross-prefix deep-state reuse runtime built atop DeepInfer for \textbf{DeepSeek-V4.1-Flash} and evaluated end-to-end on \textbf{8$\times$ Huawei Ascend~950DT} NPU clusters, accompanied by dual hardware operator stacks targeting both Huawei Ascend~950DT (CANN~9.3) and NVIDIA H200 (Hopper SM90).

By aligning runtime storage, compaction, and kernel dispatch directly with DeepSeek-V4.1-Flash's hybrid attention-span asymmetry, \sysname physically decouples read-only zero-copy local sliding-window attention (SWA, $W{=}128$) rings from sparse-CoW global \code{C2}/\code{C1} compressed MLA latents, letting concurrent subagents share 80\% of KV states zero-copy while concentrating 100\% of recovery compute on prefix-sensitive global representations. Executing Layers~\code{L0}--\code{L2} densely under the target prefix, retaining symmetric 128-token head/tail boundary guards alongside top-6\% 256-row interior divergence blocks scored via 64-dimensional Rademacher JL sketches, and repairing odd-shifted \code{C2} pooling pairs from cached \code{global\us raw} donor pages preserves exact \textbf{82.0\% vs.\ 82.0\% (0.00\,pp net shift)} macro accuracy across eight multi-agent frameworks (Section~\ref{sec:exp:accuracy}), including 99.6\% on \code{OpenCode}, 99.4\% on \code{Pi Agent}, 95.0\% on \code{Claude Code}, and 100\% on \code{RepoQA}. Dropping matched interior rows at Layer~3 contracts dense projections, \code{L14} Engram lookups, and MoE \code{grouped\us gemm} routing across 92.5\% of model depth while executing surviving queries through mask-free fused Ascend~C \code{flash\us mla\us sparse\us fwd} kernels under a single online softmax. Across our six experimental studies on 8$\times$ Huawei Ascend~950DT, this co-design accelerates $B{=}1$ full-DAG serving QPS by \textbf{1.99$\times$--4.12$\times$} across ten frameworks (mean \textbf{2.64$\times$}, Section~\ref{sec:exp:throughput}), cuts $B{=}32$ wave latency by \textbf{20.3\%--45.4\%} (mean \textbf{$-$31.8\%}, Section~\ref{sec:exp:latency}), completes \textbf{+25.1\% to +72.0\%} more tasks within a fixed 10-minute $B{=}16$ window (mean \textbf{+45.1\%}, cutting NPU-hours and serving energy per task by 20\%--42\%, Section~\ref{sec:exp:tasks}), lowers per-rank $B{=}16$ KV HBM residency by \textbf{60.5\%--64.0\%} (3.2$\times$ concurrent session capacity) and single-node KV transfer by \textbf{55.7\%--60.8\%} after TP-Head separation (Section~\ref{sec:exp:memory}), and speeds up 64K host pinning by \textbf{128.4$\times$} via 4{,}096-row coarse paging while outperforming monolithic \code{CacheBlend} by +9.0\,pt at 16.7\% lower TTFT (Section~\ref{sec:exp:params}). Combined with Ascend~950DT self-hosting economics, \sysname reduces end-to-end SWE-Pro coding inference cost to \textbf{\$0.025/task} on average (\textbf{\$0.019/task} on \code{OpenCode})---\textbf{3.2$\times$ cheaper} than exact \code{Prefix Caching} on the same 8$\times$ Ascend~950DT node and \textbf{35$\times$--205$\times$ cheaper} than mainstream commercial frontier APIs (Figure~\ref{fig:headline}).

In production multi-agent deployments, maximizing these efficiency gains requires pairing our calibrated default profile (\code{full\us pic\us page\us rows=4096}, $\gamma_{\min}{=}0.20$, $R_{\min}{=}256$, $k{=}3$ shallow layers, 128/128 head/tail guards, 256-row@6\% JL-sketch blocks, and \code{anchor\us stride=32}) with disciplined admission and lifecycle management. Infrastructure operators should route agentic traffic through \code{CompactionAwareAdmissionQueue} carrying explicit \code{X-RedKnot-Run-Id} workflow headers so collaborating subagents land in shared chunked-prefill waves rather than experiencing skip-ratio dilution from zero-reuse chat traffic, while reserving the optional higher-budget \code{Deep3-Turbo} (20.8\%) profile strictly for single-pass ultra-long extraction jobs lacking iterative tool verification. Deterministic \code{evict\us run(run\us id)} reclamation upon workflow completion, backed by the 900\,s idle TTL and 4\,GiB \code{auto\us hbm} reserve, ensures 0.0\,MiB HBM residue across all eight CP ranks, while enabling the FP32 MQA score-reduction patch and $>256$\,MiB NPU allocator trimming on Ascend~950DT prevents top-512 routing drift and CANN workspace fragmentation under sustained high-concurrency waves.

\subsection{Limitations and Operational Boundaries}
\label{sec:conclusion:limitations}

First, \sysname faces structural compute-floor and batch-composition boundaries on low-reuse or heterogeneous traffic. Running Layers~\code{L0}--\code{L2} uncompacted imposes an irreducible 7.5\% layer floor (3 of 40 layers) together with collective CP8 plan voting and 64-D JL-sketch capture, meaning prompts whose batch skippable ratio falls below $\gamma_{\min}{=}0.20$---or isolated single-turn requests with no cross-agent artifact reuse---must bypass compaction on the native fast path. First-touch cold donors with zero subsequent reuse incur a 4\%--7\% inline capture and hashing tax (Section~\ref{sec:exp:params}), requiring at least two downstream consumer reuses to amortize cleanly; while multi-agent coding and research DAGs routinely exceed this threshold by 3$\times$--15$\times$, single-shot chat endpoints do not. Moreover, because Layer-3 compaction requires unanimous all-rank CP8 agreement on batch-wide profitability ($D \ge 256 \land D/Q \ge 0.20$, Eq.~\eqref{eq:profit_gate}), co-scheduling one high-reuse subagent alongside several unshared prompts within the same 8{,}192-token chunked-prefill step can dilute $D/Q$ below 20\% and suppress compaction unless multi-tenant clusters isolate agentic queues or enforce \code{run\us id}-aware admission batching.

Second, selective deep-state skipping entails an explicit fidelity boundary on single-pass ultra-long extraction without external verification, alongside architectural coupling to hybrid SWA+MLA models. Across autonomous coding (\code{OpenCode}, \code{Pi Agent}, \code{Claude Code}), repository localization (\code{RepoQA}), and collaborative multi-agent QA, iterative tool execution and peer refinement absorb small representational perturbations, delivering exact 0.00\,pp macro parity at the default $\sim$13\% global recovery budget. On extreme single-pass 100K+ synthetic needle-in-a-haystack benchmarks with zero tool feedback (such as P1 16K--128K QA in Section~\ref{sec:exp:params}), skipping $\sim$87\% of deep global rows still trades off accuracy relative to full 100\% recomputation (57.3 vs.\ 80.4, or 68.2 under \code{Deep3-Turbo}), requiring higher recovery budgets or strict \code{span\us divergence\us threshold} fallback when L2 sketch divergence spikes. Architecturally, our \code{C2} pairwise parity reconstruction (Eq.~\eqref{eq:c2_parity}) and Layer-20 \code{C1} buffer aliasing exploit DeepSeek-V4.1-Flash's native hybrid SWA+MLA topology; porting \sysname to homogeneous GQA/MHA models requires an offline head-classification pass~\cite{xiao2025duoattention,tang2025razorattention} and load-time KV-head permutation to construct segregated pools, and supporting exact odd-parity \code{C2} shifts at \code{L8}/\code{L14} requires retaining auxiliary donor \code{global\us raw} pages unless prompt prefixes are even-aligned.

Third, our current empirical evaluation scopes live serving to single-node HBM reuse and modeled enterprise cost comparisons. All six experimental suites in Section~\ref{sec:experiments} evaluate live single-node 8$\times$ Huawei Ascend~950DT CP8-sharded HBM reuse, where 220\,GB/s intra-node HCCS/HCCL links make donor gathering virtually instantaneous. Although \sysname implements both the content-addressed NVMe SSD prefetch tier (Section~\ref{sec:key:harness}, Algorithm~\ref{alg:rkssd}) and the closed-form cross-node benefit-threshold router (Eq.~\eqref{eq:arch_rho_star}), evaluating terabyte-scale SSD spillover and multi-node RDMA/RoCE disaggregated prefill--decode contention across dozens of Ascend~950DT or NVIDIA H200 nodes remains an ongoing datacenter-scale validation effort. Likewise, the per-task dollar comparison in Figure~\ref{fig:headline}(a) combines late-2026 official commercial API list prices with amortized 8$\times$ Ascend~950DT node cost scaled by our measured SWE-Pro coding QPS speedups; realized enterprise TCO will naturally vary with local electricity tariffs, cluster utilization, and negotiated cloud pricing.

\subsection{Future Directions}
\label{sec:conclusion:future}

A natural immediate extension is replacing static recovery hyperparameters with closed-loop adaptive divergence control and cluster-scale DAG-aware scheduling. Because \code{select\us divergence\us rows} already computes per-span median and p90 L2 JL-sketch divergence statistics at Layer~3, future runtimes can dynamically modulate interior block retention per span---compressing recovery below 2\%--3\% on verbatim file-reading turns with low divergence ($\mathrm{med}(\delta)<0.05$) while expanding recovery to 15\%--20\% or triggering per-span dense fallback on semantically shifted reasoning turns without penalizing co-batched requests. At datacenter scale across multi-node Ascend~950DT superpods and H200 NVLink/InfiniBand fabrics, coupling \code{BenefitCostTransferRouter} ($\rho_b < \rho^*$) with a cluster-level warm-artifact scheduler can steer downstream subagents sharing a \code{run\us id} toward HBM-warm nodes, streaming only compact 128-token SWA window+sink halos and low-overwrite global bricks asynchronously over RDMA/HCCS overlapped with \code{L0}--\code{L2} shallow warmup whenever load spillover forces cross-node execution.

Looking toward enterprise-scale memory hierarchies, combining sub-4-bit quantized donor banks with persistent NVMe/CXL warm pools can extend reuse well beyond single-workflow lifecycles. In large software engineering organizations, hundreds of developers and automated CI agents repeatedly inspect identical monorepos across hours or days; integrating pre-RoPE 4-bit SWA donor compression (which shrinks per-token KV storage by 73\%, from 27.87\,KB down to $\sim$7.5\,KB) with our content-addressed \code{SSDHBMKVCacheManager} tier and declarative lookahead prefetching ($F_t = \operatorname{unique}(R_t \mathbin{\Vert} L_t)$, Eq.~\eqref{eq:rklookahead}) can turn ephemeral per-task HBM caches into persistent, ultra-low-cost repository-wide deep-state pools shared safely across thousands of concurrent sessions.

Finally, head-decoupled deep-state reuse opens compelling opportunities across agentic training, model--runtime co-design, and compiler automation. On-policy reinforcement learning for autonomous coding and research agents generates $G$ parallel rollouts per task that repeatedly consume identical repository snapshots and environment observations behind diverging reasoning prefixes---exhibiting even denser cross-prefix redundancy than online serving---where embedding \sysname into rollout engines can multiply training sample throughput per NPU-hour. Moving upstream into model architecture design, training future hybrid SWA+MLA models with prefix-shift-invariance regularization and phase-invariant global downsampling can shrink required shallow warmup from $k{=}3$ to $k{=}1$ layer and eliminate odd-parity \code{C2} repair altogether, while elevating our AST hooks and Ascend~C / Triton dual-bank kernels into declarative DeepInfer and TileLang compiler passes will generalize mask-free head-decoupled reuse automatically across arbitrary sliding-window, linear-attention, sparse MLA, and MoE architectures on Ascend NPUs, Hopper/Blackwell GPUs, and emerging AI accelerators.

\clearpage
\appendix
\section{Contributors}
\label{sec:contributors}

\definecolor{instXHS}{HTML}{FF2442}
\definecolor{instPKU}{HTML}{8C0000}
\definecolor{instQJ}{HTML}{1B2A80}
\definecolor{instTML}{HTML}{0E419C} 
\definecolor{instSJTU}{HTML}{B81C22}
\definecolor{instHUST}{HTML}{005BAC}
\definecolor{instHW}{HTML}{CF0A2C}
\definecolor{instTCT}{HTML}{0052D9}
\definecolor{instSGL}{HTML}{C2410C}

\newcommand{\affmark}[1]{\textsuperscript{\normalfont\color{rkBlue}#1}}

\newcommand{\rkLeadLogoCard}[6]{%
  \begin{minipage}[c]{0.488\textwidth}
    \centering
    \setlength{\fboxsep}{6pt}%
    \setlength{\fboxrule}{0.65pt}%
    \fcolorbox{rkRule}{white}{%
      \begin{minipage}[c][2.68cm][c]{\dimexpr\linewidth-2\fboxsep-2\fboxrule\relax}
        \centering
        \IfFileExists{#3}{%
          \begin{minipage}[c][2.08cm][c]{\linewidth}
            \centering
            \includegraphics[height=#1,width=#2,keepaspectratio]{#3}%
          \end{minipage}\\[4pt]
          {\fontsize{9.2}{10.6}\selectfont\bfseries\color{rkNavy}#6}%
        }{%
          \begin{minipage}[c][2.08cm][c]{\linewidth}
            \centering
            {\setlength{\fboxsep}{4pt}\colorbox{#4}{\strut\hspace{6pt}\fontsize{10.5}{12}\selectfont\bfseries\color{white}#5\hspace{6pt}}}%
          \end{minipage}\\[4pt]
          {\fontsize{9.2}{10.6}\selectfont\bfseries\color{rkNavy}#6}%
        }%
      \end{minipage}%
    }%
  \end{minipage}%
}

\newcommand{\rkPartnerLogoCard}[7]{%
  \begin{minipage}[c]{#1}
    \centering
    \setlength{\fboxsep}{4.5pt}%
    \fcolorbox{rkRule}{white}{%
      \begin{minipage}[c][1.96cm][c]{\dimexpr\linewidth-2\fboxsep-2\fboxrule\relax}
        \centering
        \IfFileExists{#4}{%
          \begin{minipage}[c][1.42cm][c]{\linewidth}
            \centering
            \includegraphics[height=#2,width=#3,keepaspectratio]{#4}%
          \end{minipage}\\[3pt]
          {\fontsize{7.1}{8.3}\selectfont\bfseries\color{rkNavy}#7}%
        }{%
          \begin{minipage}[c][1.42cm][c]{\linewidth}
            \centering
            {\setlength{\fboxsep}{3pt}\colorbox{#5}{\strut\hspace{4pt}\fontsize{8.5}{9.5}\selectfont\bfseries\color{white}#6\hspace{4pt}}}%
          \end{minipage}\\[3pt]
          {\fontsize{7.1}{8.3}\selectfont\bfseries\color{rkNavy}#7}%
        }%
      \end{minipage}%
    }%
  \end{minipage}%
}

Core contributors and project leads are listed by role; other contributors are listed in alphabetical order by last name.

\vspace{4pt}
\noindent\fcolorbox{rkRule}{rkBg}{%
\begin{minipage}{\dimexpr\textwidth-2\fboxsep-2\fboxrule\relax}
\raggedright
\linespread{1.22}\selectfont
\vspace{5pt}

\textbf{\color{rkNavy}Core Contributors}\\[3pt]
Yang Liu\affmark{1,$*$},
Junhao Hu\affmark{2,3,$*$},
Hongyan Chen\affmark{4},
Huayi Jin\affmark{1}

\vspace{7pt}
\textbf{\color{rkNavy}Contributors}\\[3pt]
Canhui Chen\affmark{1},
Guanjie Chen\affmark{7},
Ruozhou He\affmark{8},
Chenchen Hong\affmark{9},
Tiancheng Hu\affmark{2,3},
Nianqi Li\affmark{1},
Anmin Liu\affmark{2,3},
Yifei Liu\affmark{5},
Yilong Luo\affmark{2,3},
Mingxiao Ma\affmark{1},
Bing Tian\affmark{6},
Boyu Wang\affmark{7},
Yuzheng Wang\affmark{2,3},
Zhiyong Wang\affmark{1},
Biao Zhang\affmark{1}

\vspace{7pt}
\textbf{\color{rkNavy}Project Leads}\\[3pt]
Zhaokai Luo\affmark{1,$\dagger$},
Tao Xie\affmark{2,3,$\dagger$}

\vspace{5pt}
\end{minipage}}

\vspace{6pt}
\noindent\textbf{\color{rkNavy}Affiliations}\\[3pt]
{\small\color{rkText}\linespread{1.16}\selectfont
\begin{tabularx}{\textwidth}{@{}Y Y@{}}
  \affmark{1}\,Xiaohongshu Inc.\ (REDnote AI) & \affmark{2}\,Beijing Tongming Lake Information Technology Application Innovation Center \\[1.5pt]
  \affmark{3}\,Peking University & \affmark{4}\,Quanjie Inc. \\[1.5pt]
  \affmark{5}\,Shanghai Jiao Tong University & \affmark{6}\,Huazhong University of Science and Technology \\[1.5pt]
  \affmark{7}\,Huawei Technologies & \affmark{8}\,Tencent \\[1.5pt]
  \affmark{9}\,SGLang Omni Team &
\end{tabularx}}

\vspace{5pt}
{\small\color{rkText}
\noindent\affmark{$*$}\,Equal contribution.\\[1.5pt]
\noindent\affmark{$\dagger$}\,Corresponding authors: \href{mailto:luozhaokai@xiaohongshu.com}{\code{luozhaokai@xiaohongshu.com}}, \href{mailto:taoxie@pku.edu.cn}{\code{taoxie@pku.edu.cn}}.\\[1.5pt]
\noindent Project repository: \href{https://github.com/rednote-machine-learning/RedKnot}{\code{https://github.com/rednote-machine-learning/RedKnot}}.}

\vspace{8pt}
\noindent{\color{rkRule}\rule{\textwidth}{0.5pt}}
\vspace{7pt}

\noindent
\rkPartnerLogoCard{0.318\textwidth}{1.55cm}{4.45cm}{figures/rednote_logo.png}{instXHS}{REDnote}{Xiaohongshu Inc.\ (REDnote AI)}\hfill
\rkPartnerLogoCard{0.318\textwidth}{1.55cm}{4.45cm}{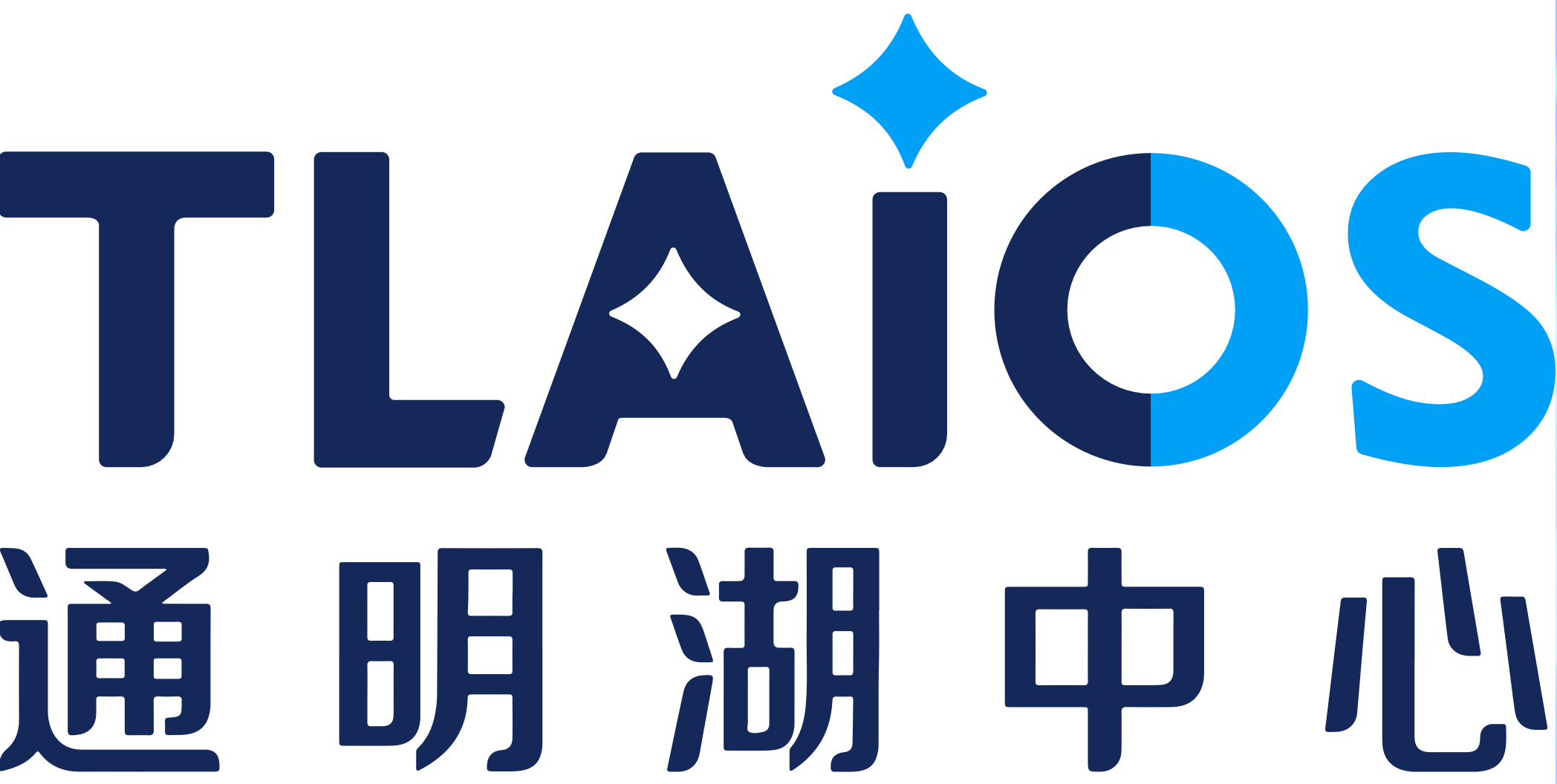}{instTML}{TML}{Beijing Tongming Lake Information Technology Application Innovation Center}\hfill
\rkPartnerLogoCard{0.318\textwidth}{1.55cm}{4.45cm}{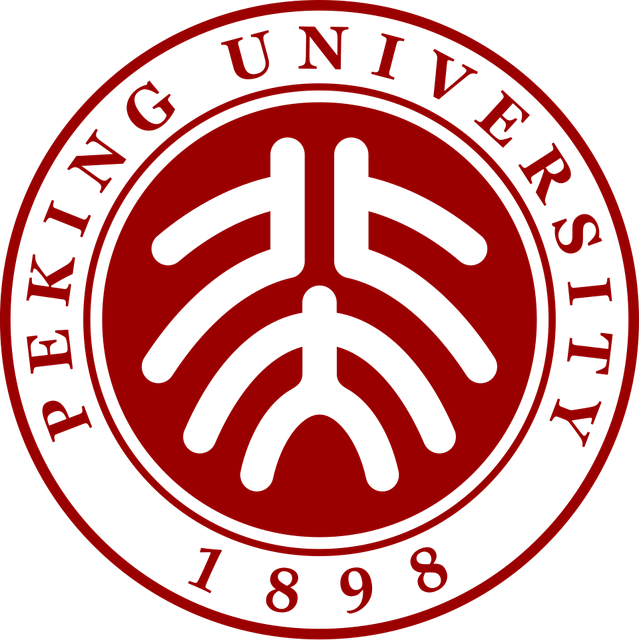}{instPKU}{PKU}{Peking University}\\[7pt]
\noindent
\rkPartnerLogoCard{0.318\textwidth}{1.34cm}{4.45cm}{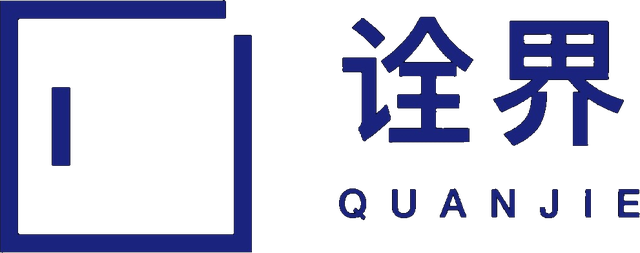}{instQJ}{QUANJIE}{Quanjie Inc.}\hfill
\rkPartnerLogoCard{0.318\textwidth}{1.34cm}{4.45cm}{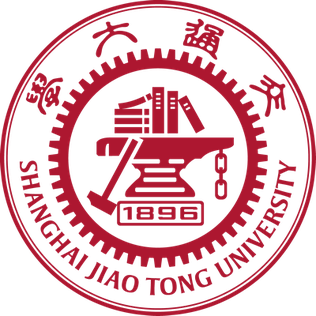}{instSJTU}{SJTU}{Shanghai Jiao Tong Univ.}\hfill
\rkPartnerLogoCard{0.318\textwidth}{1.34cm}{4.45cm}{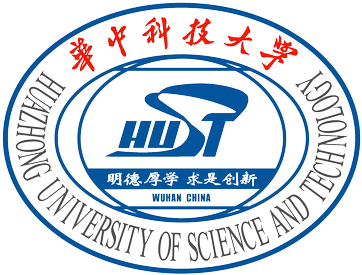}{instHUST}{HUST}{Huazhong Univ.\ of Sci.\ \& Tech.}\\[7pt]
\noindent
\rkPartnerLogoCard{0.318\textwidth}{1.36cm}{4.35cm}{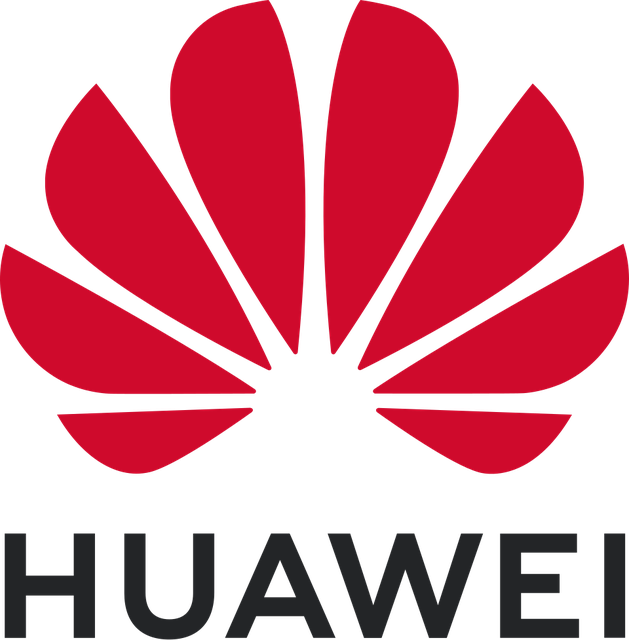}{instHW}{HUAWEI}{Huawei Technologies}\hfill
\rkPartnerLogoCard{0.318\textwidth}{0.68cm}{4.45cm}{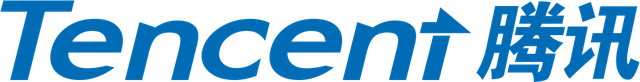}{instTCT}{Tencent}{Tencent}\hfill
\rkPartnerLogoCard{0.318\textwidth}{1.08cm}{4.15cm}{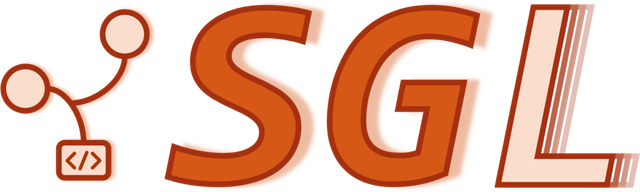}{instSGL}{SGLang}{SGLang Omni Team}\par

\clearpage
{\small\linespread{0.98}\selectfont
\bibliographystyle{unsrtnat}
\bibliography{references}}

\end{document}